\documentclass[letterpaper]{article} 
\usepackage{aaai2027}  
\usepackage[hyphens]{url}  
\usepackage{graphicx} 
\usepackage{natbib}  
\usepackage{caption} 

\usepackage{algorithm}
\usepackage{algorithmic}
\usepackage{amsmath}
\usepackage{amssymb}
\usepackage{multirow}
\usepackage[most]{tcolorbox}
\usepackage{booktabs}


\usepackage{dblfloatfix}

\usepackage{newfloat}
\usepackage{listings}
\DeclareCaptionStyle{ruled}{labelfont=normalfont,labelsep=colon,strut=off} 
\floatstyle{ruled}
\newfloat{listing}{tb}{lst}{}
\floatname{listing}{Listing}

\usepackage{booktabs}

\title{Beyond Alignment: Aspect-Centered Evidence Reasoning for End-to-End Multimodal Aspect-Based Sentiment Analysis}
\author{
    Written by AAAI Press Staff\textsuperscript{\rm 1}\thanks{With help from the AAAI Publications Committee.}\\
    AAAI Style Contributions by Peter Patel Schneider,
    Sunil Issar,\\
    J. Scott Penberthy,
    George Ferguson,
    Hans Guesgen,
    Francisco Cruz\equalcontrib\corresponding,
    Marc Pujol-Gonzalez\equalcontrib\corresponding
}
\affiliations{
    \textsuperscript{\rm 1}Association for the Advancement of Artificial Intelligence\\

    1101 Pennsylvania Ave, NW Suite 300\\
    Washington, DC 20004 USA\\
    proceedings-questions@aaai.org
}

\title{Alignment Is Not Usefulness: Aspect-Centered Evidence Reasoning for Multimodal Aspect-Based Sentiment Analysis}
\author {
    Yitong Zhu\textsuperscript{\rm 1, 2}\equalcontrib,
    Hao Zheng\textsuperscript{\rm 3}\equalcontrib,
    Yiwen Chen\textsuperscript{\rm 4},
    Man Luo\textsuperscript{\rm 5}\equalcontrib,
    David Whitney\textsuperscript{\rm 2}\corresponding
}
\affiliations {
    \textsuperscript{\rm 1}the Hong Kong University of Science and Technology (Guangzhou)\\
    \textsuperscript{\rm 2}University of California, Berkeley\\
    \textsuperscript{\rm 3}TENCENT\\
    \textsuperscript{\rm 4}the Chinese University of Hong Kong, Shenzhen\\
    \textsuperscript{\rm 5}Beijing Normal- Hongkong Baptist University \\
    yzhu162@connect.hkust-gz.edu.cn, howzheng@tencent.com, 120090894@link.cuhk.edu.cn,
    t330026115@mail.bnbu.edu.cn,dwhitney@berkeley.edu
}

\begin{document}

\maketitle

\begin{abstract}
Multimodal Aspect-Based Sentiment Analysis (MABSA) integrates textual and visual information to identify aspect terms and predict their sentiment polarities in multimodal social media posts. Existing methods mainly rely on aspect--image alignment followed by multimodal fusion, overlooking that aligned visual information may not provide useful sentiment evidence. To address this limitation, we propose ACER, an Aspect-Centered Evidence Reasoning framework for end-to-end MABSA. Going beyond alignment-based fusion, ACER treats each candidate aspect as an independent reasoning unit and evaluates its supporting evidence before prediction. Specifically, it collects aspect-specific textual and visual evidence through query-conditioned attention, and progressively estimates aspect--image alignment, visual sentiment usefulness, and overall evidence sufficiency. These evidence decisions guide the filtering of unsupported aspect candidates and the selective weighting of visual information according to its sentiment usefulness. To supervise the intermediate reasoning process, we employ large language models and multimodal large language models as offline teachers to generate structured aspect-level annotations, while inference requires only the original text--image pair. We further introduce a human-verified evidence-level diagnostic protocol for evaluating textual evidence grounding, aspect--image alignment, visual sentiment usefulness, and aspect-specific visual evidence roles beyond conventional task-level metrics. Experiments on Twitter-2015 and Twitter-2017 show that ACER achieves state-of-the-art performance and substantially outperforms recent large multimodal models, demonstrating the effectiveness of aspect-centered evidence reasoning.
\end{abstract}

\section{Introduction}

Multimodal social media posts express opinions through both text and images, making fine-grained sentiment understanding increasingly important. Multimodal Aspect-Based Sentiment Analysis (MABSA) aims to extract aspect terms and predict their sentiment polarities from an image--text pair~\cite{Gandhi2023Survey, ZHAO2024102552}. Unlike sentence-level sentiment analysis~\cite{Su2023SGML}, MABSA requires reasoning at the aspect level: a single post may contain multiple opinion targets, each relying on different textual opinions and visual cues. Consequently, effective MABSA requires not only identifying aspect-specific evidence but also determining how each modality should contribute to different aspects.

Existing MABSA methods have progressively incorporated richer visual information, evolving from multimodal fusion~\cite{Ling2022VLPMAMBSAs} to aspect-aware visual grounding~\cite{Liu2025DASCO} and, more recently, LLM-assisted reasoning~\cite{Han2025DEQA, Xiao2025Chimera}. Although these approaches differ in architecture, they largely share the assumption that visual information aligned with a target aspect should be incorporated into sentiment prediction. This has motivated increasingly sophisticated alignment strategies, including cross-modal attention, vision--language pre-training, and generated visual descriptions. However, semantic alignment alone does not determine whether visual information is useful for sentiment prediction.

\begin{figure}[t]
    \centering
    \includegraphics[width=\columnwidth]{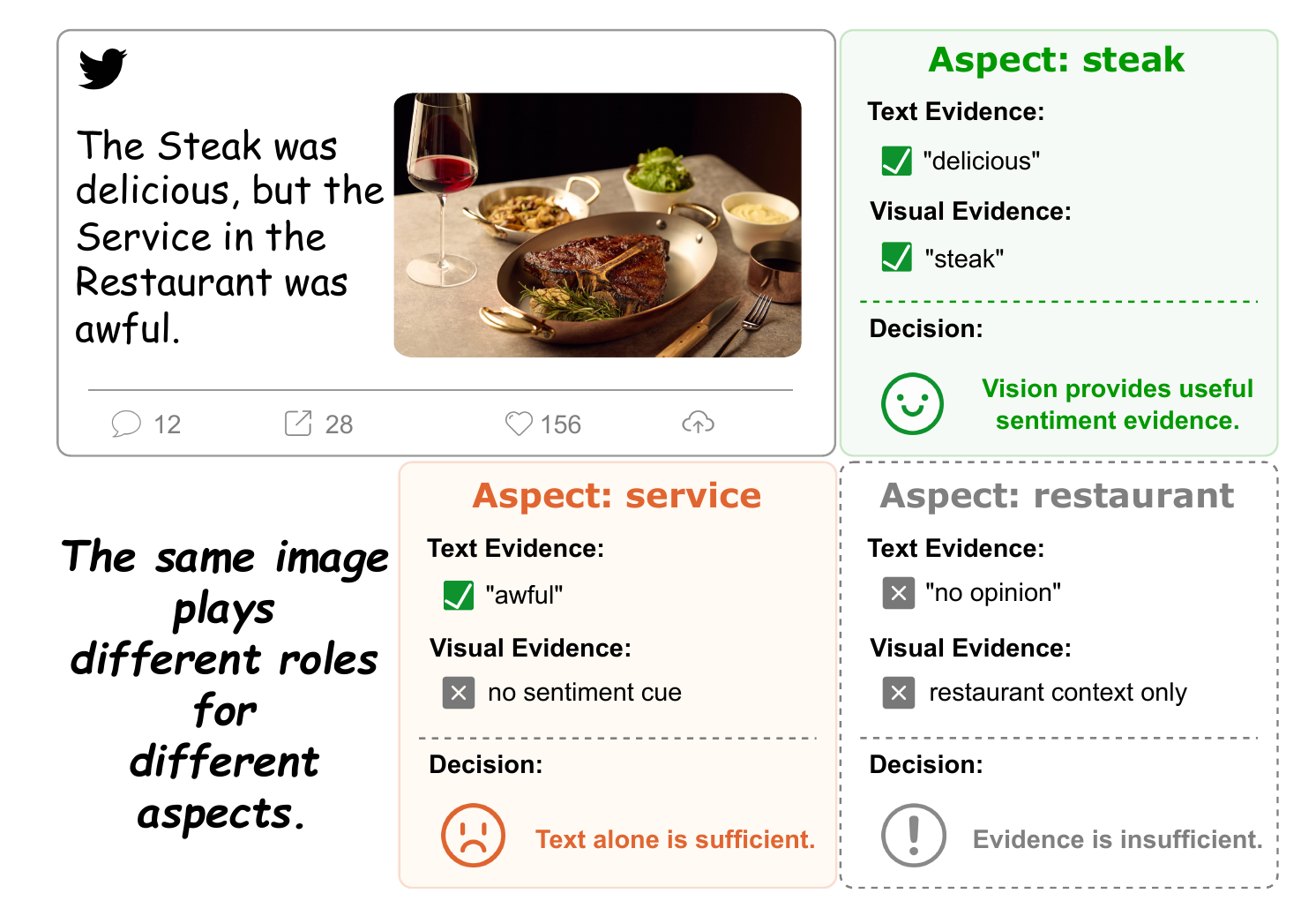}
    \caption{
    Motivation of ACER. The same image may serve different evidence roles for different aspects.
    }
    \label{fig:intro}
\end{figure}

We argue that a key challenge of MABSA lies in \textbf{aspect-level evidence mismatch}: visually aligned information may not provide useful sentiment evidence. An aligned region may merely provide contextual information, while sentiment may be determined entirely by textual opinions even when relevant visual regions exist. As illustrated in Figure~\ref{fig:intro}, the image provides useful sentiment evidence for \emph{steak}, but contributes little to \emph{service}, whose sentiment is expressed by text, and provides no useful evidence for \emph{restaurant}, which is only a contextual entity. Treating all aligned visual information as equally informative may therefore introduce noisy evidence, interfere with sentiment prediction, and promote unsupported aspect candidates. Effective end-to-end MABSA consequently requires answering three sequential questions for each candidate aspect: \emph{1)~Is the visual evidence aligned with the aspect? 2)~Is it sentiment-diagnostic? 3)~Is the overall evidence sufficient to support this candidate?}

To address these challenges, we propose \textbf{ACER} (\textbf{A}spect-\textbf{C}entered \textbf{E}vidence \textbf{R}easoning), an evidence reasoning framework for end-to-end MABSA. Going beyond direct alignment-based fusion~\cite{ZOU2025111369, yang2024datauncertaintyawarelearningmultimodal}, ACER treats each decoded aspect as an independent reasoning unit. For each candidate, it collects aspect-specific textual and visual evidence and evaluates it through three complementary assessments: aspect--image alignment, visual sentiment usefulness, and overall evidence sufficiency. These assessments guide candidate verification and sentiment prediction. During training, structured evidence generated offline by LLMs/MLLMs supervises the reasoning process, whereas inference requires only the original text--image pair.

Existing benchmarks~\cite{ju2021jml} evaluate whether predicted aspect--sentiment pairs are correct, leaving the quality of evidence representations largely unexplored. To bridge this gap, we introduce a human-verified \textbf{evidence-level diagnostic protocol} that evaluates textual evidence grounding, aspect--image alignment, visual sentiment usefulness, and aspect-specific visual evidence roles. Beyond conventional task-level metrics, the protocol enables fine-grained diagnosis of how multimodal models represent aspect-specific evidence.

Our contributions are summarized as follows:

\begin{itemize}

\item We propose ACER, an aspect-centered evidence reasoning framework that separately models semantic alignment and sentiment usefulness, enabling evidence-guided aspect verification and sentiment prediction for end-to-end MABSA.

\item To remove the need for inference-time LLMs, we introduce a structured evidence supervision scheme that distills evidence reasoning knowledge from offline LLM/MLLM teachers into the student model.

\item Beyond conventional end-task metrics, we introduce a human-verified evidence-level diagnostic protocol for evaluating aspect-specific multimodal evidence representations.

\end{itemize}

\section{Related Work}

\subsection{Multimodal Aspect-Based Sentiment Analysis}

Recent MABSA methods have improved multimodal representation learning through aspect-aware interaction, vision--language pre-training, and external semantic knowledge. TomBERT introduces target-oriented multimodal attention to capture aspect-relevant visual information~\cite{Yu2019TOMBERT}, while CMMT models cross-modal interactions through multitask learning~\cite{yang2022cmmt}. Vision--language pre-training further strengthens multimodal representations~\cite{Ling2022VLPMAMBSAs,zhu2025internvl3exploringadvancedtraining}, and recent methods explore conditional relation modeling~\cite{liu-etal-2025-multimodal}, noise-aware alignment~\cite{An2026NGNN}, and generated visual descriptions~\cite{Han2025DEQA}. Most existing methods directly fuse aspect-aligned visual features, although such content may be contextual rather than sentiment-discriminative. ACER instead evaluates alignment, usefulness, and evidence sufficiency before candidate verification and sentiment prediction.

\subsection{LLM-Assisted Evidence Supervision}

Large language models (LLMs) and multimodal large language models (MLLMs) have increasingly been used as teachers, annotators, and rationale generators. Prior studies show that intermediate reasoning signals can provide richer supervision than task labels alone~\cite{wei2023chainofthoughtpromptingelicitsreasoning}, while rationale-based distillation enables smaller models to benefit from large teachers without using them during inference~\cite{hsieh2023distillingstepbystepoutperforminglarger}. In MABSA, existing studies mainly use LLMs or MLLMs to generate visual descriptions~\cite{Han2025DEQA}, cognitive or aesthetic reasoning cues~\cite{Xiao2025Chimera}, dependency-guided explanations~\cite{wang2026explainablemultimodalaspectbasedsentiment}, or detailed reasoning annotations~\cite{Liu_Xue_Lin_Tu_Xu_Li_2026}. Different from methods that directly introduce generated descriptions or free-form rationales as additional inputs, ACER converts offline teacher outputs into structured supervision for textual evidence grounding, aspect--image alignment, and visual sentiment usefulness. The teachers are used only during supervision construction, while the student performs fully end-to-end prediction from the original text--image pair without LLM or MLLM calls at inference time.

\begin{figure*}[t]
    \centering
    \includegraphics[width=\textwidth]{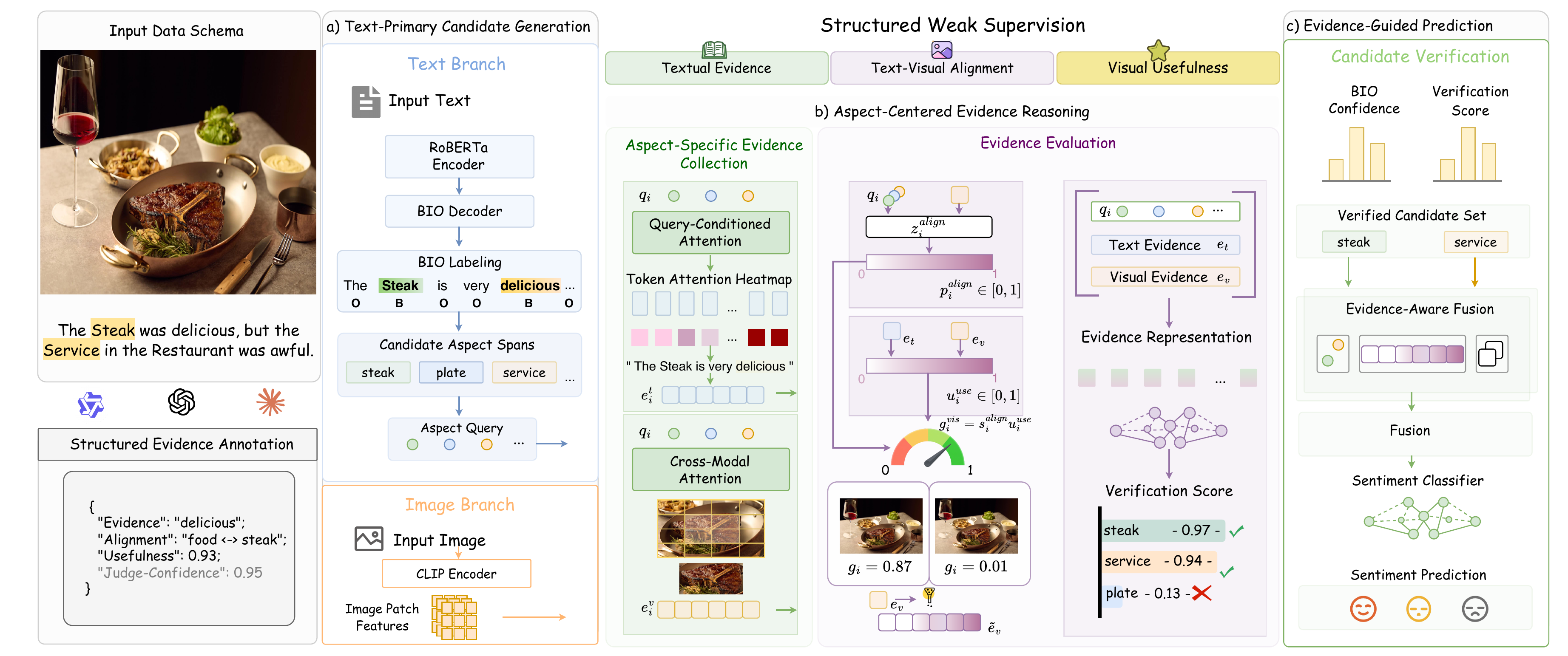}
    \caption{Overview of the ACER framework. Given a text--image pair, ACER first generates
    candidate aspects from text, then for each candidate performs evidence collection,
    usefulness estimation, and sufficiency verification, followed by evidence-guided
    sentiment prediction. LLM/MLLM-generated structured evidence supervises the
    intermediate modules only during training.}
    \label{fig:framework}
\end{figure*}

\section{Methodology}
\label{sec:method}

\subsection{Problem Definition and Framework Overview}
\label{sec:problem}

Given a text--image pair $(T,I)$, where $T=\{x_1,\ldots,x_n\}$ is the input text and $I$ is the
associated image, end-to-end Multimodal Aspect-Based Sentiment Analysis (MABSA) aims to predict

\begin{equation}
\widehat{\mathcal Y}
=
\{(a_i,\widehat{s}_i)\}_{i=1}^{K},
\end{equation}
where $a_i$ is an aspect span explicitly mentioned in the text and $\widehat{s}_i\in\mathcal C$ is its predicted sentiment polarity, with $\mathcal C=\{\textit{negative},\textit{neutral},\textit{positive}\}$. Since gold aspect spans are unavailable during inference, the model must jointly identify aspect terms and predict their sentiments.

As illustrated in Figure~\ref{fig:framework}, ACER formulates end-to-end MABSA as an aspect-centered evidence reasoning process. It first generates candidate aspects from the text and then independently collects and evaluates textual and visual evidence for each candidate. The resulting evidence decisions are used to remove unsupported candidates and selectively incorporate visual information into sentiment prediction.

During training, intermediate evidence decisions are supervised by structured annotations generated offline by LLMs or MLLMs. During inference, ACER requires only the original text--image pair and introduces no additional teacher-model cost.

\subsection{Text-Primary Candidate Generation}
\label{sec:candidate_generation}

The input text is first encoded into contextual token representations
$H=\{h_1,\ldots,h_n\}$. A BIO sequence labeling decoder predicts token-level labels, from which contiguous aspect spans are decoded into the candidate set $\mathcal A_{\mathrm{cand}}=\{a_i\}_{i=1}^{K_{\mathrm{cand}}}$.

For a candidate aspect $a_i$ spanning token positions $\mathcal I_i=\{l_i,\ldots,r_i\}$, its contextual representations are aggregated into an aspect query:

\begin{equation}
q_i
=
\frac{1}{|\mathcal I_i|}
\sum_{j\in\mathcal I_i} h_j.
\end{equation}

The aspect query $q_i$ serves as the anchor for all subsequent evidence collection and evaluation. ACER performs this process independently for every candidate so that different aspects can retrieve different textual expressions and visual regions.

\subsection{Aspect-Centered Evidence Reasoning}
\label{sec:evidence_reasoning}

Given an aspect query $q_i$, ACER first collects candidate-specific textual and visual evidence and then evaluates whether the collected evidence is reliable and sufficient for downstream prediction. Unless otherwise specified, $f_{*}(\cdot)$ denotes an independently parameterized feed-forward network. Predictors $f_{\mathrm{align}}$, $f_{\mathrm{use}}$, and $f_{\mathrm{ver}}$ output scalar logits, $f_{\mathrm{sent}}$ outputs sentiment-class logits, and $f_{\mathrm{rep}}$ and $f_{\mathrm{fuse}}$ output vector representations. Throughout this section, we use $p$ for probabilities, $\ell$ for pre-softmax attention scores, and $\phi$ for unnormalized ranking scores, so that quantities of different nature are never denoted by the same symbol.

\subsubsection{Aspect-Specific Evidence Collection}
\label{sec:evidence_collection}

\paragraph{Textual Opinion Evidence.}

Given aspect query $q_i$, ACER applies query-conditioned attention
over the contextual token representations. The attention score,
normalized weight, and aggregated textual evidence are computed as

\begin{equation}
\begin{aligned}
\ell_{ij}^{t}
&=
\frac{
(W_q^{t}q_i)^{\top}(W_k^{t}h_j)
}{
\sqrt{d_t}
},
\\
\alpha_{ij}^{t}
&=
\operatorname{softmax}_{j}
\left(
\ell_{ij}^{t}
\right),
\\
e_i^{t}
&=
\sum_{j=1}^{n}
\alpha_{ij}^{t}W_v^{t}h_j,
\end{aligned}
\end{equation}
where $W_q^{t}$, $W_k^{t}$, and $W_v^{t}$ are learnable
projections, $d_t$ is the key dimension of the textual attention,
and the softmax is normalized over all text tokens.
The resulting $e_i^{t}$ summarizes the textual context most
relevant to candidate $a_i$.

\paragraph{Aspect-Specific Visual Evidence.}

The input image is encoded by a pretrained vision encoder into
patch-level representations
$V=\{v_1,\ldots,v_m\}$.
ACER retrieves candidate-relevant visual regions through
cross-modal attention:

\begin{equation}
\begin{aligned}
\ell_{ik}^{v}
&=
\frac{
(W_q^{v}q_i)^{\top}(W_k^{v}v_k)
}{
\sqrt{d_v}
},
\\
\beta_{ik}^{v}
&=
\operatorname{softmax}_{k}
\left(
\ell_{ik}^{v}
\right),
\\
e_i^{v}
&=
\sum_{k=1}^{m}
\beta_{ik}^{v}W_v^{v}v_k,
\end{aligned}
\end{equation}
where $d_v$ is the key dimension of the visual attention and the
softmax is normalized over image patches. At this stage,
$e_i^{v}$ only represents the visual content most relevant to the
candidate; it has not yet been determined whether this content is
semantically aligned or sentiment-useful.

\subsubsection{Evidence Evaluation}
\label{sec:evidence_evaluation}

ACER progressively evaluates the collected evidence through three
decisions: aspect--image alignment, visual sentiment usefulness,
and evidence sufficiency verification.

\paragraph{Aspect--Image Alignment.}

Alignment determines whether the collected visual evidence
semantically corresponds to candidate aspect $a_i$. The aspect
query is first projected into the visual evidence space and then
combined with the visual evidence:

\begin{equation}
\begin{aligned}
q_i^{e}
&=
W_e q_i,
\\
z_i^{\mathrm{align}}
&=
[q_i^{e};e_i^{v};q_i^{e}\odot e_i^{v}],
\end{aligned}
\end{equation}

where $[\cdot;\cdot]$ denotes vector concatenation and $\odot$
denotes element-wise multiplication. The alignment probability is
estimated as

\begin{equation}
p_i^{\mathrm{align}}
=
\sigma
\left(
f_{\mathrm{align}}
\left(
z_i^{\mathrm{align}}
\right)
\right),
\end{equation}
where $\sigma(\cdot)$ is the sigmoid function and
$p_i^{\mathrm{align}}\in[0,1]$ represents the probability that the
visual evidence is semantically associated with the candidate
aspect.

\paragraph{Visual Sentiment Usefulness.}

Semantic alignment does not necessarily imply that the visual
evidence contains sentiment-discriminative information. ACER
therefore predicts visual usefulness based on the collected
textual evidence, visual evidence, and alignment result:

\begin{equation}
p_i^{\mathrm{use}}
=
\sigma
\left(
f_{\mathrm{use}}
\left(
[e_i^{t};e_i^{v};p_i^{\mathrm{align}}]
\right)
\right),
\end{equation}
where $p_i^{\mathrm{use}}\in[0,1]$ represents the conditional
probability that the aligned visual evidence is useful for
aspect-level sentiment prediction.

To preserve the dependency between alignment and usefulness, ACER
constructs a hierarchical visual gate and applies it to the
collected visual evidence:

\begin{equation}
\begin{aligned}
g_i^{\mathrm{vis}}
&=
p_i^{\mathrm{align}}\,p_i^{\mathrm{use}},
\\
\widetilde e_i^{v}
&=
g_i^{\mathrm{vis}}e_i^{v}.
\end{aligned}
\end{equation}

Here the alignment probability is used deliberately twice: it
conditions the usefulness predictor and also participates
explicitly in the gate, so that visual evidence is suppressed when
it is either unrelated to the candidate aspect or insufficiently
informative for sentiment prediction.

\paragraph{Evidence Sufficiency Verification.}

ACER next evaluates whether the collected evidence is sufficient
to support the candidate aspect. The aspect query, textual
evidence, and usefulness-gated visual evidence are combined into

\begin{equation}
h_i^{\mathrm{rep}}
=
f_{\mathrm{rep}}
\left(
[q_i;e_i^{t};\widetilde e_i^{v}]
\right),
\end{equation}
where $h_i^{\mathrm{rep}}$ is the evidence-aware candidate
representation. The evidence verification probability is then
computed as

\begin{equation}
p_i^{\mathrm{ver}}
=
\sigma
\left(
f_{\mathrm{ver}}
\left(
h_i^{\mathrm{rep}}
\right)
\right),
\end{equation}
where $p_i^{\mathrm{ver}}\in[0,1]$ denotes the probability that
candidate $a_i$ is supported by sufficient aspect-specific
evidence.

The BIO decoder and the evidence verifier therefore play
complementary roles: the former proposes possible aspect spans
from the text, whereas the latter determines whether each proposal
should be retained based on its supporting evidence.

\subsection{Evidence-Guided Prediction}
\label{sec:prediction}

After evidence collection and evaluation, ACER first removes
unsupported candidate aspects and then performs sentiment
prediction for the retained candidates.

\subsubsection{Candidate Verification}
\label{sec:candidate_verification}

Let $p_i^{\mathrm{bio}}$ denote the span-level proposal confidence
assigned to candidate $a_i$ by the BIO decoder, obtained by
aggregating the token-level tag probabilities over the span through
their geometric mean:

\begin{equation}
p_i^{\mathrm{bio}}
=
\left(
\prod_{j\in\mathcal I_i}
p(y_j)
\right)^{1/|\mathcal I_i|},
\end{equation}
where $p(y_j)$ is the probability of the predicted BIO tag at
position $j$. ACER then combines proposal confidence with evidence
verification confidence:

\begin{equation}
\phi_i^{\mathrm{asp}}
=
\rho\log p_i^{\mathrm{bio}}
+
(1-\rho)\log p_i^{\mathrm{ver}},
\end{equation}
where $\rho\in[0,1]$ balances the two confidence sources. The
verified candidate set is defined as

\begin{equation}
\widehat{\mathcal A}
=
\left\{
a_i\in\mathcal A_{\mathrm{cand}}
\mid
\phi_i^{\mathrm{asp}}>\tau_{\mathrm{asp}}
\right\}.
\end{equation}

Since $\phi_i^{\mathrm{asp}}$ is computed in the log domain, we retain a candidate when $\phi_i^{\mathrm{asp}}>\tau_{\mathrm{asp}}$, where $\tau_{\mathrm{asp}}=\log \pi_{\mathrm{asp}}$ and $\pi_{\mathrm{asp}}$ denotes the equivalent confidence threshold in the original probability domain.

Since evidence verification operates on complete spans decoded by
the BIO decoder, it only retains or removes candidate aspects and
does not modify their boundaries or introduce new spans.

\subsubsection{Sentiment Prediction}
\label{sec:sentiment_prediction}

For each verified candidate, ACER first refines the original
aspect query using its collected evidence:

\begin{equation}
q_i'
=
\operatorname{LN}
\left(
q_i
+
W_r[e_i^{t};\widetilde e_i^{v}]
\right),
\end{equation}
where $W_r$ projects the concatenated evidence into the same
dimensional space as $q_i$, and $\operatorname{LN}(\cdot)$ denotes
layer normalization.

The refined query and the collected evidence are subsequently
integrated into the final evidence-aware representation:

\begin{equation}
e_i^{\mathrm{fuse}}
=
\operatorname{LN}
\left(
f_{\mathrm{fuse}}
\left(
[q_i';e_i^{t};\widetilde e_i^{v}]
\right)
\right).
\end{equation}

The two steps play complementary roles: the query refinement in
$q_i'$ injects evidence into the aspect anchor to enable
query-level interaction, whereas the subsequent fusion retains the
original evidence vectors so that fine-grained textual and visual
cues are not lost after refinement.

The sentiment distribution and final polarity are obtained as

\begin{equation}
\begin{aligned}
p_i^{\mathrm{sent}}
&=
\operatorname{softmax}
\left(
f_{\mathrm{sent}}
\left(
e_i^{\mathrm{fuse}}
\right)
\right),
\\
\widehat{s}_i
&=
\arg\max_{c\in\mathcal C}
p_{i,c}^{\mathrm{sent}}.
\end{aligned}
\end{equation}

The final output consists of the verified candidate aspects
$a_i\in\widehat{\mathcal A}$ and their corresponding predicted
sentiments $\widehat{s}_i$.

Unlike conventional multimodal fusion, visual information enters
sentiment prediction only through the gated representation
$\widetilde e_i^{v}$. Therefore, semantically aligned but
sentiment-uninformative visual cues are suppressed before final
fusion.

\subsection{Training}
\label{sec:training}

ACER is jointly trained using the original task annotations and
offline structured evidence annotations. The offline teachers are
used only to prepare supervision and are not required at inference
time.

\subsubsection{Offline Structured Evidence Annotation}

Standard MABSA datasets provide aspect--sentiment pairs but do not
explicitly annotate the intermediate evidence reasoning process.
We therefore employ LLMs or MLLMs as offline teachers to generate
structured annotations for each gold aspect:

\begin{equation}
E_i
=
\left(
E_i^{t},
r_i^{\mathrm{align}},
r_i^{\mathrm{use}}
\right),
\end{equation}
where $E_i^{t}$ denotes the textual evidence span,
$r_i^{\mathrm{align}}$ is the aspect--image alignment label, and
$r_i^{\mathrm{use}}$ is the visual usefulness label.

To train candidate verification, ACER constructs a mixed candidate
set:

\begin{equation}
\mathcal A_{\mathrm{train}}
=
\mathcal A_{\mathrm{gold}}
\cup
\mathcal A_{\mathrm{online}}
\cup
\mathcal A_{\mathrm{synthetic}},
\end{equation}
where $\mathcal A_{\mathrm{gold}}$ contains gold aspect spans,
$\mathcal A_{\mathrm{online}}$ contains hard negative candidates
generated by the current BIO decoder, and
$\mathcal A_{\mathrm{synthetic}}$ contains automatically
constructed negative spans. Gold aspects are assigned positive
verification targets, while unmatched online and synthetic
candidates are treated as negative examples.

\subsubsection{Training Objective}

All components are jointly optimized using

\begin{equation}
\begin{aligned}
\mathcal L
&=
\mathcal L_{\mathrm{bio}}
+
\lambda_1\mathcal L_{\mathrm{evidence}}
+
\lambda_2\mathcal L_{\mathrm{ver}}
+
\lambda_3\mathcal L_{\mathrm{sent}},
\\
\mathcal L_{\mathrm{evidence}}
&=
\mathcal L_{\mathrm{text}}
+
\mathcal L_{\mathrm{align}}
+
\mathcal L_{\mathrm{use}}.
\end{aligned}
\end{equation}

Here, $\mathcal L_{\mathrm{bio}}$, $\mathcal L_{\mathrm{ver}}$, and
$\mathcal L_{\mathrm{sent}}$ supervise BIO labeling, candidate
verification, and aspect-level sentiment classification, respectively.
The evidence objective supervises the three intermediate decisions
against the teacher annotations: $\mathcal L_{\mathrm{text}}$ aligns the
attention weights $\alpha_{ij}^{t}$ with the evidence span $E_i^{t}$,
while $\mathcal L_{\mathrm{align}}$ and $\mathcal L_{\mathrm{use}}$ use the
labels $r_i^{\mathrm{align}}$ and $r_i^{\mathrm{use}}$. The coefficients
$\lambda_1$, $\lambda_2$, and $\lambda_3$ balance these objectives.

\section{Experiments}

\subsection{Experimental Setup}
\label{sec:setup}

\paragraph{Datasets.}
We evaluate ACER on two widely used MABSA benchmarks, \textbf{Twitter-2015} and \textbf{Twitter-2017}~\cite{ijcai2019p751}, each consisting of image-text tweets annotated with aspect terms and their sentiment polarities (negative, neutral, positive). The detail of the datasets and its preprocessing are shown in the \textbf{Appendix A.1}. Besides, we build a new Evidence dataset based on them shown in the following section.

\paragraph{Baselines and Evaluation Metrics.}

We compare ACER with representative MABSA methods, including
UMT~\cite{yu-etal-2020-improving-multimodal},
JML~\cite{ju2021jml},
VLP~\cite{ling2022vlpMambsa},
CMMT~\cite{yang2022cmmt},
AoM~\cite{zhou2023aom},
DEQA~\cite{Han2025DEQA},
CLAMP~\cite{HE2027109403}, and
MABSA-RL~\cite{huang2024utilizinglargelanguagemodels}, which the detail of the above baselines are shown in \textbf{Appendix A.2}. Results for competing methods
are taken from their original papers under the same benchmark splits and
should therefore be interpreted as comparisons with published results
rather than matched multi-seed reproductions. Following prior work~\cite{Han2025DEQA}, Precision, Recall, and F1 are used for MATE and JMABSA, whereas Accuracy and Macro-F1 are reported for MASC. In addition, we evaluate evidence reasoning using the proposed diagnostic protocol.

\paragraph{Implementation Details.}
We use RoBERTa-base~\cite{liu2019robertarobustlyoptimizedbert} as the text
encoder and a frozen CLIP ViT-B/32~\cite{radford2021learning} as the image
encoder, from which we take patch-level visual features. The offline
evidence teacher is instantiated with \texttt{GPT-5.5-2026-04-23}. The loss weights $\lambda_1$, $\lambda_2$, and
$\lambda_3$ are set to $1.0$, $0.5$, and $1.0$, respectively. We set $\rho=0.5$ and the log-domain verification threshold to $\tau_{\mathrm{asp}}=\log 0.5\approx-0.69$, corresponding to a geometric-mean confidence threshold of $0.5$. The prompt template of the offline evidence teacher,
detailed implementation settings, and a
hyperparameter sensitivity analysis are provided in the \textbf{Appendix~B.2, A.3, D}, separately. During inference, ACER relies solely on
the input text and image, without gold aspects or any LLM calls.


\begin{table*}[t]
\centering
\fontsize{9}{11}\selectfont
\renewcommand{\arraystretch}{1.08}
\begin{tabular}{lc@{\hspace{12pt}}ccc@{\hspace{12pt}}ccc}
\toprule
\multirow{2}{*}{\textbf{Model}}
&
\multirow{2}{*}{\textbf{Year}}
&
\multicolumn{3}{c}{\textbf{Twitter-2015}}
&
\multicolumn{3}{c}{\textbf{Twitter-2017}}
\\
\cmidrule(lr){3-5}
\cmidrule(lr){6-8}
&
&
\textbf{P}
&
\textbf{R}
&
\textbf{F1}
&
\textbf{P}
&
\textbf{R}
&
\textbf{F1}
\\
\midrule

UMT$\dagger$
& 2021
& 58.4 & 61.3 & 59.8
& 62.3 & 62.4 & 62.4 \\

JML$\dagger$
& 2022
& 65.0 & 63.2 & 64.1
& 66.5 & 65.5 & 66.0 \\

VLP$\dagger$
& 2022
& 65.1 & 68.3 & 66.6
& 66.9 & 69.2 & 68.0 \\

CMMT$\dagger$
& 2022
& 64.6 & 68.7 & 66.5
& 67.6 & 69.4 & 68.5 \\

AoM$\dagger$
& 2023
& 67.9 & 69.3 & 68.6
& 68.4 & 71.0 & 69.7 \\

DEQA$\dagger$
& 2025
& 64.0 & 64.7 & 64.4
& 64.3 & 63.9 & 64.1 \\

MABSA-RL$\dagger$
& 2025
& 70.3 & 71.7 & 71.0
& 73.2 & 73.1 & 73.1 \\

AETS $\dagger$
& 2025
& 69.7 & 74.7 & 72.1
& 72.6 & 73.7 & 73.1 \\

CLAMP $\dagger$
& 2025
& 67.2 $\pm$ 0.31
& 68.3 $\pm$ 0.29
& 67.7 $\pm$ 0.25
& 68.2 $\pm$ 0.31
& 69.7 $\pm$ 0.33
& 68.9 $\pm$ 0.16 \\

\midrule
\textbf{ACER}
&
\textbf{Ours}
&
\textbf{73.6 $\pm$ 0.19}
&
\textbf{75.6 $\pm$ 0.11}
&
\textbf{74.6 $\pm$ 0.08}
&
\textbf{75.1 $\pm$ 0.06}
&
\textbf{75.6 $\pm$ 0.13}
&
\textbf{75.4 $\pm$ 0.12}
\\

\bottomrule
\end{tabular}
\caption{
Main results on Twitter-2015/2017.
Results with $\dagger$ for prior methods are taken from their original papers. ACER is reported as the mean and std over three random seeds.
Best results are in bold.
}
\label{tab:main-results}
\end{table*}

\subsection{Evidence-level Diagnostic Protocol}
\label{sec:protocol}

Standard MABSA metrics evaluate the correctness of predicted aspect--sentiment pairs, but do not show whether the predictions are supported by appropriate multimodal evidence. We therefore introduce an \textbf{evidence-level diagnostic protocol} to examine how models use aspect-specific textual and visual evidence. All diagnostic capabilities are evaluated using Macro-F1, with detailed metric definitions, sampling procedures, annotation guidelines, and quality-control protocols provided in \textbf{Appendix~B}.

\paragraph{Diagnostic Subset.}

We construct a human-verified diagnostic subset of \textbf{400 aspect-level instances} from the held-out test splits of Twitter-2015 and Twitter-2017. Preliminary MLLM annotations are used only for stratified sampling and are never treated as evaluation ground truth. Two annotators independently label textual evidence, aspect--image alignment, and visual sentiment usefulness without access to the MLLM drafts or model predictions. Before adjudication, they achieve a token-level F1 of \textbf{87.4\%} for textual evidence and Cohen's $\kappa$ scores of \textbf{0.86} and \textbf{0.78} for alignment and usefulness, respectively. Human adjudication revises \textbf{16.8\%}, \textbf{10.5\%}, and \textbf{22.3\%} of the corresponding preliminary MLLM annotations, confirming that the final evaluation labels reflect human judgment.

\paragraph{Diagnostic Metrics.}
We evaluate four representation-level capabilities using Macro-F1: \textit{Textual Evidence Grounding}, \textit{Aspect--Image Alignment}, \textit{Visual Sentiment Usefulness}, and \textit{Aspect-specific Visual Evidence Role}. The last is a three-way classification among unaligned, aligned-but-non-useful, and sentiment-useful visual evidence.


\subsection{Main Results}
\label{sec:main-results}

Table~\ref{tab:main-results} reports the end-to-end JMABSA results on Twitter-2015 and Twitter-2017. ACER is trained with structured evidence supervision generated by GPT-5.5 as an offline evidence teacher. Because ACER is designed as an end-to-end evidence-reasoning framework, we center the main comparison on JMABSA and defer the subtask results (MATE and MASC) to \textbf{Appendix~C.1}. Across both datasets, ACER consistently attains the best F1. On Twitter-2015, it raises the previous best F1 from 72.1\% to 74.6\%, a gain of 2.5 points, while simultaneously delivering the highest precision (73.6\%). On Twitter-2017, ACER improves the previous best F1 by 2.3 points, from 73.1\% to 75.4\%, again leading in precision (75.1\%). Besides, ACER maintains a tighter balance between precision and recall than prior methods, indicating more reliable end-to-end aspect--sentiment prediction. Together, these results show that explicitly reasoning about evidence quality yields consistent improvements on complete multimodal aspect-based sentiment analysis.

\subsection{Comparison with Large Multimodal Models}
\label{sec:llm-comparison}

\begin{table}[t]
\centering
\small
\begin{tabular}{lcccccc}
\toprule
\multirow{2}{*}{\textbf{Model}}
& \multicolumn{3}{c}{\textbf{Twitter-2015}}
& \multicolumn{3}{c}{\textbf{Twitter-2017}} \\
\cmidrule(lr){2-4}
\cmidrule(lr){5-7}
&
\textbf{P} & \textbf{R} & \textbf{F1}
&
\textbf{P} & \textbf{R} & \textbf{F1} \\
\midrule
Qwen3.7-Plus & 50.2 & 53.4 & 51.8 & 55.1 & 56.9 & 56.0 \\
Claude Opus 4.8 & 53.7 & 59.7 & 56.5 & 57.4 & 58.9 & 58.1 \\
GPT-5.5      & 53.9 & 62.2 & 57.8 & 58.2 & 60.7 & 59.4 \\
\midrule
\textbf{ACER} & \textbf{73.6} & \textbf{75.6} & \textbf{74.6} & \textbf{75.1} & \textbf{75.6} & \textbf{75.4} \\
\bottomrule
\end{tabular}
\caption{
Comparison with general-purpose large multimodal models on end-to-end JMABSA. All LMMs are evaluated via direct prompting under the same prediction protocol.
}
\label{tab:llm}
\end{table}

As shown in Table~\ref{tab:llm}, directly prompted general-purpose MLLMs perform substantially worse than ACER on end-to-end JMABSA. GPT-5.5, the strongest evaluated MLLM, obtains F1 scores of 57.8 and 59.4 on Twitter-2015 and Twitter-2017, whereas ACER achieves 74.6 and 75.4, corresponding to absolute gains of 16.8 and 16.0 points. The consistent gaps in both precision and recall indicate that direct prompting without task-specific training remains insufficient for jointly extracting aspect spans and assigning aspect-specific sentiments. By learning task-specific evidence reasoning from offline supervision, ACER achieves more reliable end-to-end predictions without requiring MLLM calls during inference. Model size, training cost, and inference latency are reported in the \textbf{Appendix G.}

\subsection{Ablation Study}
\label{sec:ablation}

Table~\ref{tab:ablation} reports the main ablation results on JMABSA. All variants underperform the full ACER model, confirming the contribution of each component. \textit{w/o Verification} produces the largest degradation on Twitter-2017 and a substantial drop on Twitter-2015, highlighting the importance of filtering unsupported aspect candidates. \textit{w/o Vis. Evidence} performs worst on Twitter-2015, showing that visual information remains beneficial when selectively incorporated. The declines of \textit{w/o Supervision} confirm the value of structured intermediate supervision, while \textit{w/o Usefulness} shows that distinguishing visual alignment from sentiment usefulness provides additional gains. Results for further ablation settings and intermediate subtasks are provided in \textbf{Appendix~C.1}.

\begin{table}[t]
    \centering
    \small
        \begin{tabular}{lcccccc}
        \toprule
        \multirow{2}{*}{\textbf{Model}}
        & \multicolumn{3}{c}{\textbf{Twitter-2015}}
        & \multicolumn{3}{c}{\textbf{Twitter-2017}} \\
        \cmidrule(lr){2-4}
        \cmidrule(lr){5-7}
        &
        \textbf{P} & \textbf{R} & \textbf{F1} & \textbf{P} &
        \textbf{R} & \textbf{F1} \\
        \midrule
        w/o Supervision
        & 70.1 & 73.2 & 71.6
        & 71.4 & 73.1 & 72.2 \\
        w/o Usefulness
        & 69.5 & 72.9 & 71.2
        & 73.8 & 74.1 & 74.0 \\
        w/o Verification
        & 68.8 & 72.4 & 70.6
        & 67.9 & 72.2 & 70.0 \\
        w/o Vis. Evidence
        & 69.1 & 70.8 & 69.9
        & 72.4 & 71.9 & 72.2 \\
        \midrule
        \textbf{ACER} & \textbf{73.6} & \textbf{75.6} & \textbf{74.6} & \textbf{75.1} & \textbf{75.6} & \textbf{75.4}
        \\
        \bottomrule
        \end{tabular}
    \caption{
    Ablation study on the JMABSA task.
    }
    \label{tab:ablation}
\end{table}

\begin{table}[t]
\centering
\small
\setlength{\tabcolsep}{4pt}
\begin{tabular}{lcccccc}
\toprule
\multirow{2}{*}{\textbf{Teacher}} &
\multicolumn{3}{c}{\textbf{Twitter-2015}} &
\multicolumn{3}{c}{\textbf{Twitter-2017}} \\
\cmidrule(lr){2-4}
\cmidrule(lr){5-7}
&
\textbf{P} & \textbf{R} & \textbf{F1} & \textbf{P}
& \textbf{R} & \textbf{F1} \\
\midrule
Qwen3-VL & 71.9 & 74.7 & 73.3 & 73.4 & 74.7 & 74.0 \\
GPT-4o & 72.3 & 74.9 & 73.6 & 73.8 & 74.8 & 74.3 \\
Claude~Opus 4.8 & 73.4 & 75.1 & 74.2 & 74.8 & \textbf{75.9} & \textbf{75.4} \\
GPT-5.5 & \textbf{73.6} & \textbf{75.6} & \textbf{74.6} & \textbf{75.1} & 75.6 & \textbf{75.4} \\
\bottomrule
\end{tabular}
\caption{
Effect of different evidence teachers on end-to-end JMABSA performance. The teacher is only used to generate offline evidence supervision during training.
}
\label{tab:teacher-effect}
\end{table}

\begin{table}[t]
\centering
\small
\setlength{\tabcolsep}{5.0pt}
\begin{tabular}{lcccc}
\toprule
\textbf{Model}
& \textbf{Text-Evi. F1}$\uparrow$
& \textbf{Align. F1}$\uparrow$
& \textbf{Use. F1}$\uparrow$
& \textbf{Role F1}$\uparrow$ \\
\midrule
TomBERT
& 55.8
& 59.6
& 48.7
& 45.9 \\

AoM
& 59.7
& 64.1
& 54.3
& 51.6 \\

DEQA
& 66.9
& 71.4
& 62.8
& 59.7 \\

\textbf{ACER}
& \textbf{76.2}
& \textbf{81.0}
& \textbf{75.1}
& \textbf{71.8} \\
\bottomrule
\end{tabular}
\caption{Evidence-level diagnostic results on the human-verified test subset.}
\label{tab:behavioral-diagnostics}
\end{table}

\subsection{Robustness to Different Evidence Teachers}
\label{sec:teacher-effect}

Table~\ref{tab:teacher-effect} reports the impact of different evidence teachers. Stronger teachers consistently yield stronger students on both datasets, with Claude~4.8 and GPT-5.5 performing best and GPT-4o and Qwen3-VL slightly lower. The gains come mainly from higher precision at comparable recall, indicating that higher-quality supervision helps ACER make more reliable aspect-level predictions rather than merely increasing coverage. Note that the teacher and the compared multimodal LLMs play different roles: the former only provides offline structured supervision during training, while the latter perform the task directly without it. As the gains hold across teachers from different families (Claude, GPT, Qwen) and no teacher is used at inference, they stem from better evidence supervision rather than any specific model, avoiding information leakage or self-evaluation.

\subsection{Evidence-level Diagnostic Results}

As shown in Table~\ref{tab:behavioral-diagnostics}, ACER achieves the best performance across all four evidence-level metrics under our evidence-level diagnostic protocol.  For each model, we freeze the trained backbone and attach the same
lightweight diagnostic probes to its aspect-level textual and visual representations. The probes are trained on the human-annotated diagnostic dev set and evaluated on the held-out diagnostic test set. For fairness, the same probe architectures, optimization settings, and gold aspect inputs are used for all models, including ACER. Compared with DEQA, it improves textual evidence grounding and aspect--image alignment by 9.3 and 9.6 F1 points, while obtaining larger gains of 12.3 and 12.1 points on visual usefulness and evidence role classification. These results show that ACER more accurately distinguishes visual alignment from sentiment usefulness, supporting its aspect-centered evidence reasoning design.

\subsection{Case Study}
\label{sec:case}

\begin{figure}[t]
    \centering
    \includegraphics[width=\columnwidth]{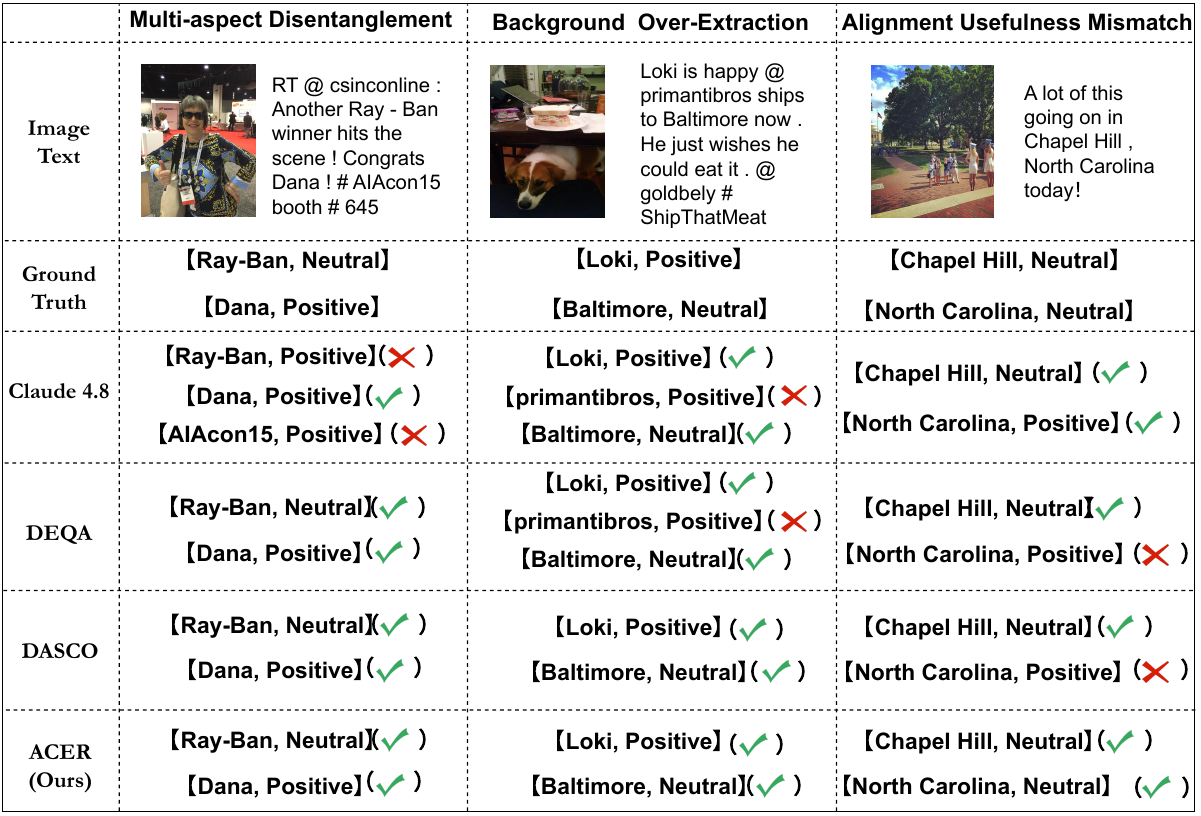}
    \caption{Case study comparing ACER with Claude 4.8, DEQA, and DASCO on
    three representative types of aspect-level evidence mismatch.}
    \label{fig:case}
\end{figure}
Figure~\ref{fig:case} presents three representative evidence reasoning cases corresponding to the main challenges in end-to-end MABSA. In the first example, ACER successfully distinguishes aspect-specific sentiments within the same post, avoiding sentiment transfer across different opinion targets. The second example demonstrates that evidence-guided verification effectively rejects unsupported background entities, reducing over-extraction. The third example highlights the central motivation of ACER: semantically aligned visual content does not necessarily provide useful sentiment evidence. By explicitly distinguishing alignment from usefulness, ACER avoids incorrect visual interference and produces more reliable predictions. Additional failure cases and remaining limitations are discussed in \textbf{Appendix~F}.

\section{Conclusion and Future Work}
\label{sec:conclusion}

In this paper, we proposed ACER, an end-to-end MABSA framework that performs aspect-centered evidence reasoning before prediction. Rather than directly fusing multimodal representations, ACER progressively collects aspect-specific evidence and assesses its reliability through alignment, usefulness estimation, and verification to guide aspect and sentiment prediction. Experiments show that ACER consistently improves end-to-end MABSA while offering more interpretable reasoning via the proposed evidence-level diagnostic protocol. In future work, we will extend ACER to more challenging scenarios such as videos and multi-image inputs.

\bibliography{aaai2027}

\clearpage
\appendix

\section{Appendix}

\subsection{A. Detailed Experimental Setup}
\label{app:experimental_setup}

This section provides additional details on the datasets,
data preprocessing, implementation settings, baseline reproduction,
and evaluation metrics used in our experiments.

\subsubsection{A.1 Dataset Statistics and Preprocessing}
\label{app:dataset}

\paragraph{Datasets.}
We conduct experiments on Twitter-2015 and Twitter-2017,
two widely used benchmarks for multimodal aspect-based sentiment
analysis.
Each instance consists of a textual post and its associated image,
and may contain one or more explicitly mentioned aspect terms.
Each aspect is annotated with one of three sentiment polarities:
\textit{positive}, \textit{neutral}, or \textit{negative}.
We follow the standard training, development, and test splits adopted
in previous studies. Table~\ref{tab:dataset_statistics} summarizes the dataset statistics. Here, ``\#Posts'' denotes the number of image--text pairs, while
``\#Aspects'' denotes the total number of annotated aspect--sentiment instances.
Since a post may contain multiple aspect terms, the number of aspects is generally larger than the number of posts.

\begin{table*}[t]
\centering
\small
\setlength{\tabcolsep}{5pt}
\begin{tabular}{llrrrrrrr}
\toprule
\textbf{Dataset}
& \textbf{Split}
& \textbf{\#Posts}
& \textbf{\#Aspects}
& \textbf{Positive}
& \textbf{Neutral}
& \textbf{Negative}
& \textbf{Avg. Length}
& \textbf{Avg. Aspects}
\\
\midrule
\multirow{3}{*}{Twitter-2015}
& Train & 2,101 & 3,179 & 928 & 1,883 & 368 & 16.72 & 1.51 \\
& Dev.  &   727 & 1,122 & 303 &   670 & 149 & 16.74 & 1.54 \\
& Test  &   674 & 1,037 & 317 &   607 & 113 & 17.05 & 1.54 \\
\midrule
\multirow{3}{*}{Twitter-2017}
& Train & 1,746 & 3,562 & 1,508 & 1,638 & 416 & 16.21 & 2.04 \\
& Dev.  &   577 & 1,176 &   515 &   517 & 144 & 16.37 & 2.04 \\
& Test  &   587 & 1,234 &   493 &   573 & 168 & 16.38 & 2.10 \\
\bottomrule
\end{tabular}
\caption{
Statistics of Twitter-2015 and Twitter-2017.
Avg. Length denotes the average number of tokens per post,
and Avg. Aspects denotes the average number of annotated aspects
per post.
}
\label{tab:dataset_statistics}
\end{table*}

\paragraph{Input Encoding and Preprocessing.}
We use the tokenizer associated with RoBERTa-base to process the
input text and truncate or pad each sequence to a maximum length of 128 tokens.
The BIO annotations are mapped to the corresponding subword tokens,
and predicted spans are converted back to the original token
boundaries for evaluation.
Images are converted to RGB format and processed using the standard
CLIP ViT-B/32 preprocessing pipeline, including resizing and
normalization to an input resolution of $224\times224$.
We retain patch-level visual representations for aspect-specific
evidence collection, while the CLIP visual encoder remains frozen
during training.
No additional textual augmentation or image augmentation is applied.

\subsubsection{A.2 Baseline Reproduction}
\label{app:baseline_reproduction}

\paragraph{Compared methods.}
We compare ACER with representative end-to-end MABSA methods
covering early sequence-labeling adaptations, joint multimodal
learning, vision--language pre-training, aspect-aware denoising, and
LLM-assisted reasoning.

\begin{itemize}
    \item \textbf{UMT-collapse}~\cite{yu-etal-2020-improving-multimodal} adapts a unified
    multimodal Transformer originally developed for multimodal
    sequence labeling to joint MABSA by collapsing aspect boundary
    and sentiment labels into a unified tagging space.

    \item \textbf{JML}~\cite{ju2021jml} jointly performs aspect
    extraction and sentiment classification with an auxiliary
    cross-modal relation detection objective.

    \item \textbf{VLP-MABSA}~\cite{ling2022vlpMambsa} employs a
    task-specific vision--language pre-training framework and a
    unified multimodal encoder--decoder for the three MABSA
    subtasks.

    \item \textbf{CMMT}~\cite{yang2022cmmt} introduces a
    cross-modal multitask Transformer that models text-guided
    multimodal interactions and uses auxiliary visual supervision.

    \item \textbf{AoM}~\cite{zhou2023aom} explicitly detects
    aspect-relevant textual tokens and visual regions and models
    their interactions to reduce irrelevant multimodal information.

    \item \textbf{DEQA}~\cite{Han2025DEQA} reformulates MABSA as a
    description-enhanced question-answering problem and uses
    generated visual descriptions to support multimodal reasoning.

    \item \textbf{AETS}~\cite{Zhu2025AETS} enhances aspect
    representations and simplifies multi-aspect textual contexts to
    improve the association between aspect terms and their
    corresponding sentiment expressions.
\end{itemize}

\paragraph{Result sources.}
For baselines whose complete results under the standard
Twitter-2015 and Twitter-2017 splits are available in the original
publications, we report the published results.

Results quoted from the corresponding publications are marked with
$\dagger$, while results obtained from our reproduction are marked
with $\ddagger$.
We do not infer or manually calculate unreported metrics unless the
required prediction outputs are publicly available.

\subsubsection{A.3 Implementation Details}
\label{app:implementation}

\paragraph{Model configuration.}
We use RoBERTa-base~\cite{liu2019robertarobustlyoptimizedbert} as the textual
encoder and CLIP ViT-B/32~\cite{radford2021learning} as the visual
encoder. The visual encoder is kept frozen during training, while its
patch-level representations are retained for aspect-specific visual
evidence collection. The textual encoder is partially frozen with the remaining components. The hidden dimensions of the textual and visual representations are
projected to a shared evidence space of dimension 256.
The query-conditioned textual attention and cross-modal visual
attention contain 8 attention heads.
Dropout with a rate of 0.3 is applied to the evidence
representations and prediction layers.

Unless otherwise specified, GPT-5.5 is used as the default offline
evidence teacher.
The teacher generates structured evidence annotations before student
training and is never accessed during validation or inference.
Experiments with alternative teachers are conducted using the same
student architecture and training configuration.

\paragraph{Optimization.}
ACER is jointly optimized using AdamW.
A shared learning rate is used, both values are set to
2e-5. We use a weight decay of 0.01 and apply cosine learning-rate decay with a warm-up ratio of
0.1. The model is trained for at most 35 epochs with a batch
size of 32.
Gradients are clipped to a maximum norm of
1.0.
Model selection is performed on the development set according to
JMABSA F1, and early stopping is applied
with a patience of 5 epochs.

The loss coefficients in
$\mathcal{L}
=
\mathcal{L}_{\mathrm{bio}}
+
\lambda_1\mathcal{L}_{\mathrm{evidence}}
+
\lambda_2\mathcal{L}_{\mathrm{ver}}
+
\lambda_3\mathcal{L}_{\mathrm{sent}}$
are set to
$\lambda_1=1.0$,
$\lambda_2=0.5$, and
$\lambda_3=1.0$.
All hyperparameters are selected using only the dev set.

\paragraph{Training and inference.}
We report the mean and standard deviation over three runs with random seeds. The experiments are implemented in PyThon 3.10. Training is conducted on six NVIDIA RTX 4090 GPUs. During inference, ACER receives only the original text--image pair. Neither gold aspect spans, structured evidence annotations, nor LLM/MLLM teacher calls are required.

\subsubsection{A.4 Evaluation Metrics}
\label{app:evaluation_metrics}

We evaluate ACER on three standard MABSA tasks:
Multimodal Aspect Term Extraction (MATE),
Multimodal Aspect Sentiment Classification (MASC), and
Joint Multimodal Aspect-Based Sentiment Analysis (JMABSA).

\paragraph{MATE.}
MATE evaluates whether a model correctly extracts aspect terms from the
input text. A predicted aspect is counted as correct only when its
textual span exactly matches a gold aspect boundary; sentiment polarity
is not considered. We report micro-averaged precision (P), recall (R),
and F1.

\paragraph{MASC.}
MASC evaluates sentiment classification under the gold-aspect setting,
where the model predicts one of three sentiment classes (positive,
neutral, or negative) for each gold aspect span. We report classification
accuracy (Acc) and Macro-F1.

\paragraph{JMABSA.}
JMABSA evaluates complete end-to-end aspect--sentiment pair prediction. A
prediction is counted as correct only when both the aspect span and its
associated sentiment polarity match a gold pair. Unlike MASC, gold aspect
spans are not provided during inference. We report micro-averaged
precision (P), recall (R), and F1.

Unless otherwise specified, all metrics are reported as percentages, and
results for ACER and reproduced baselines are given as the mean and
standard deviation over multiple random seeds.

\subsection{B. Human Annotation Protocol for Evidence Diagnostics}
\label{appendix:annotation_protocol}

This appendix describes the annotation criteria, human review
procedure, and reliability analysis used to construct the
evidence-level diagnostic subset. The purpose of this process is to
ensure that the diagnostic labels are not directly inherited from
the MLLM teacher used to generate preliminary evidence annotations.

\subsubsection{B.1 Diagnostic Annotation Dimensions}
\label{appendix:annotation_dimensions}

Each diagnostic case consists of a text--image pair and a target
aspect. The annotation protocol considers three evidence dimensions:
textual opinion evidence, aspect--image alignment, and visual
sentiment usefulness.

\paragraph{Textual Opinion Evidence.}

Annotators identify the minimal text span that provides direct
sentiment evidence for the target aspect. The selected span should
contain the opinion-bearing expression associated with the aspect,
rather than general contextual information.

For example, given the sentence
``The steak was delicious, but the service was awful,''
the textual evidence for \textit{steak} is \textit{delicious},
whereas the evidence for \textit{service} is \textit{awful}.
If no explicit textual expression supports the target aspect, the
case is annotated as having no textual opinion evidence.

\paragraph{Aspect--Image Alignment.}

Aspect--image alignment determines whether the image contains
visual content that semantically corresponds to the target aspect.
An aspect is labeled as aligned when the aspect itself, or a clearly
recognizable visual representation of it, appears in the image.

Alignment does not require the image to express sentiment. For
example, an image containing a waiter may be aligned with the aspect
\textit{service}, even when the waiter's appearance provides no
evidence about whether the service is good or bad.

\paragraph{Visual Sentiment Usefulness.}

Visual sentiment usefulness determines whether the aligned visual
content provides discriminative information for predicting the
sentiment of the target aspect. A visual cue is labeled as useful
only when it contributes aspect-specific sentiment evidence beyond
merely depicting the aspect or providing scene context.

Accordingly, visual usefulness is evaluated separately from
alignment. An image may be aligned with an aspect but still be
labeled as not useful when it does not convey sentiment-relevant
information.

\subsubsection{B.2 MLLM Draft Generation Template}
\label{appendix:mllm_annotation_template}

We use an MLLM to generate preliminary evidence annotations for each
text--image pair and target aspect. The model is instructed to identify
the minimal textual evidence span, determine whether the image is
semantically aligned with the aspect, and assess whether the aligned
visual content provides sentiment-discriminative information. The annotation template is shown below. The target aspect and its corresponding sentiment label are obtained from the original dataset annotations. The MLLM output is used only as an annotation draft and is not directly treated as diagnostic ground truth.

\begin{figure*}[t]
\centering
\begin{tcolorbox}[
    colback=gray!4,
    colframe=gray!45,
    boxrule=0.5pt,
    arc=2mm,
    left=2mm, right=2mm, top=1.5mm, bottom=1.5mm,
    title=\textbf{Two-Stage Offline Structured Evidence Annotation Prompt},
    fonttitle=\small
]
\small

\textbf{Phase 1 --- Structured Visual Description.}

\textbf{Role.} Convert an image into a structured, \emph{factual} visual
description for downstream evidence annotation.

\textbf{Task.} Describe only visible and verifiable visual facts. Do not
infer sentiment, opinions, causes, product quality, or any non-visual
attribute (price, service, delivery, battery, performance).
Non-visual aspects may appear \emph{only} if present in OCR or directly
depicted. Report unclear/occluded/low-resolution content under
\texttt{uncertain\_visual\_facts}; if the image is uninformative, say so
explicitly and leave \texttt{visual\_aspects} empty.

\textbf{Output (JSON).}
\begin{verbatim}
{
  "global_caption": "...",
  "scene": "product photo / selfie / screenshot / ...",
  "objects": [{"name","attributes","location"}],
  "ocr": ["visible text"],
  "region_descriptions": [{"description","related_objects"}],
  "visual_aspects": ["screen, design, color, ..."],
  "uncertain_visual_facts": ["ambiguous / occluded facts"]
}
\end{verbatim}

\textbf{Phase 2 --- Aspect-Level Evidence Annotation.}

\textbf{Role.} Given the text, target aspect, gold sentiment, and the
Phase-1 visual description, annotate the evidence supporting the
aspect-level sentiment. Do \emph{not} re-describe the image, use external
knowledge, or question the gold label; the label only guides evidence
localization.

\textbf{Annotation dimensions.}
\begin{itemize}
    \item \textbf{Textual evidence:} minimal exact span(s) copied from the
    text; prefer opinion/event spans; exclude the aspect itself;
    type $\in \{\texttt{explicit\_opinion}, \texttt{implicit\_context},
    \texttt{none}\}$; flag if a span contains the aspect
    (down-weighted in training).
    \item \textbf{Aspect--image alignment:} whether the visual description
    visibly corresponds to the aspect
    ($\{\texttt{aligned}, \texttt{not\_aligned}, \texttt{uncertain}\}$,
    with score $\in [0,1]$). Names/places/brands require OCR or explicit
    visual identification.
    \item \textbf{Visual sentiment relevance:} whether the visual facts
    help judge the aspect's sentiment
    ($\{\texttt{relevant}, \texttt{irrelevant}, \texttt{uncertain}\}$,
    with score $\in [0,1]$). Alignment does \emph{not} imply relevance.
\end{itemize}

\textbf{Output (JSON).}
\begin{verbatim}
{
  "record_id","image_id","target_aspect",
  "sentiment_label","sentiment_name",
  "text_evidence": ["exact span(s)"],
  "text_evidence_type": "explicit_opinion / implicit_context / none",
  "text_evidence_contains_aspect": false,
  "aspect_image_alignment": "aligned / not_aligned / uncertain",
  "aspect_image_alignment_score": 0.0,
  "visual_sentiment_relevance": "relevant / irrelevant / uncertain",
  "visual_sentiment_relevance_score": 0.0,
  "confidence": 0.0,
  "quality_flags": ["no_text_evidence, noisy_ocr, ..."],
  "short_reason": "based only on text + visual description"
}
\end{verbatim}
Return valid JSON only, without markdown or extra text.
\end{tcolorbox}
\caption{The two-stage offline prompt used to generate structured
evidence annotations. Phase~1 produces a factual visual description;
Phase~2 annotates aspect-level textual/visual evidence, alignment, and
sentiment relevance on top of it.}
\label{fig:prompt}
\end{figure*}

\subsubsection{B.3 Human Annotation and Adjudication}
\label{appendix:human_review}

The preliminary MLLM annotations are used only for stratified sampling
and are not shown to the human annotators. Two annotators independently
label every selected instance using the original text, image, target
aspect, and gold sentiment label. They do not have access to either the
MLLM drafts or the predictions of ACER and the compared baselines.

For textual evidence grounding, each annotator selects the minimal
text span that supports the sentiment toward the target aspect, or
assigns none when no identifiable textual evidence is present.
For aspect--image alignment, the annotators determine whether the image
visibly depicts or explicitly identifies the target aspect. Visual
sentiment usefulness is judged only for aligned instances and indicates
whether the visual content contributes sentiment-discriminative
information rather than merely depicting the aspect.

Disagreements are resolved through discussion and adjudication. Cases
that remain ambiguous are excluded from the final diagnostic subset.
The aspect-specific visual evidence role is then deterministically
derived from the adjudicated alignment and usefulness labels as
Unaligned, Aligned--Non-useful, or
Sentiment-useful. All diagnostic results are computed against
these final human-adjudicated annotations.

\subsubsection{B.4 Annotation Reliability}
\label{appendix:annotation_reliability}

We measure inter-annotator agreement before adjudication. For textual
evidence grounding, we report token-level F1 and exact-match accuracy
between the spans independently selected by the two annotators. For
aspect--image alignment and visual sentiment usefulness, we report raw
agreement and Cohen's $\kappa$. Usefulness agreement is calculated only
over instances that both annotators judge to be aspect-aligned. We also
report agreement for the three-way visual evidence role derived from
their alignment and usefulness decisions.


\begin{table}[t]
\centering
\small
\setlength{\tabcolsep}{4.5pt}
\begin{tabular}{lcc}
\toprule
\textbf{Annotation Dimension}
& \textbf{Metric}
& \textbf{Score} \\
\midrule
Textual evidence grounding
& Token-level F1
& 87.4\% \\

Textual evidence grounding
& Exact match
& 78.6\% \\

Aspect--image alignment
& Cohen's $\kappa$
& 0.86 \\

Aspect--image alignment
& Raw agreement
& 93.3\% \\

Visual sentiment usefulness
& Cohen's $\kappa$
& 0.78 \\

Visual sentiment usefulness
& Raw agreement
& 89.4\% \\

Visual evidence role
& Cohen's $\kappa$
& 0.75 \\

Visual evidence role
& Raw agreement
& 84.6\% \\
\bottomrule
\end{tabular}
\caption{Inter-annotator agreement before adjudication.}
\label{tab:inter_annotator_agreement}
\end{table}

As shown in Table~\ref{tab:inter_annotator_agreement}, the annotators achieve
strong agreement across all dimensions. Alignment exhibits higher
agreement than visual usefulness, reflecting the additional difficulty
of determining whether aligned visual content contributes
sentiment-discriminative information. Agreement is lowest for the
derived three-way evidence role because it requires both underlying
visual judgments to be correct.

\subsubsection{B.5 Revision Analysis}
\label{appendix:annotation_revision}

After adjudication, we compare the final human annotations with the
preliminary MLLM drafts to quantify how frequently human verification
changes the automatically generated labels. Each annotation is
categorized as \textit{unchanged}, \textit{corrected}, or
\textit{discarded}.

For textual evidence grounding, an annotation is considered corrected
when the adjudicated span differs from the MLLM span through expansion,
reduction, replacement, or removal. For alignment and usefulness, a
correction indicates that the final categorical label differs from the
MLLM draft. The visual evidence role is derived separately from the
initial MLLM labels and final human labels and is considered corrected
when the resulting three-way category changes.

The correction rate for dimension $d$ is defined as

\begin{equation}
    \frac{N_d^{\mathrm{corrected}}}
{N_d^{\mathrm{reviewed}}},
\end{equation}
where $N_d^{\mathrm{corrected}}$ is the number of MLLM annotations
changed after human adjudication and $N_d^{\mathrm{reviewed}}$ is the
total number of reviewed annotations for dimension $d$.

\begin{table}[t]
\centering
\small
\setlength{\tabcolsep}{4.5pt}
\begin{tabular}{lccc}
\toprule
\textbf{Dimension}
& \textbf{Unchanged}
& \textbf{Corrected}
& \textbf{Discarded} \\
\midrule
Textual evidence grounding
& 80.8\%
& 16.8\%
& 2.4\% \\

Aspect--image alignment
& 87.4\%
& 10.5\%
& 2.1\% \\

Visual sentiment usefulness
& 74.6\%
& 22.3\%
& 3.1\% \\

Visual evidence role
& 72.1\%
& 24.8\%
& 3.1\% \\
\bottomrule
\end{tabular}
\caption{Comparison between the preliminary MLLM drafts and final human annotations.}
\label{tab:annotation_revision}
\end{table}

Table~\ref{tab:annotation_revision} shows that visual usefulness
requires the most frequent correction, followed by textual evidence
grounding and aspect--image alignment. The derived visual evidence role
has the highest revision rate because a change in either alignment or
usefulness may alter its category. These results demonstrate that the
final diagnostic labels are not direct reproductions of the MLLM
outputs.

\subsubsection{B.6 Final Diagnostic Subset}
\label{appendix:diagnostic_statistics}

After adjudication and the removal of unresolved cases, the final
diagnostic subset contains 400 aspect-level instances from the held-out
development and test splits of Twitter-2015 and Twitter-2017. We retain
160 development instances for fitting and selecting diagnostic probes,
while the remaining 240 test instances are reserved exclusively for
the final evidence-level evaluation. The subset is balanced across the
two source datasets.

\begin{table}[t]
\centering
\small
\setlength{\tabcolsep}{5.5pt}
\begin{tabular}{lccc}
\toprule
\textbf{Dataset}
& \textbf{Development}
& \textbf{Test}
& \textbf{Total} \\
\midrule
Twitter-2015
& 80
& 120
& 200 \\

Twitter-2017
& 80
& 120
& 200 \\
\midrule
Total
& 160
& 240
& 400 \\
\bottomrule
\end{tabular}
\caption{Statistics of the human-verified diagnostic subset.}
\label{tab:diagnostic_statistics}
\end{table}

The final annotations support four representation-level evaluations.
Textual evidence grounding is evaluated through evidence-span
prediction, aspect--image alignment and visual sentiment usefulness are
evaluated as binary classification tasks, and aspect-specific visual
evidence role is evaluated as a three-way classification among
\textsc{Unaligned}, \textsc{Aligned--Non-useful}, and
\textsc{Sentiment-useful}. All reported results use Macro-F1.

\subsection{C. Additional Results}

\subsubsection{C.1 Results on Intermediate Subtasks}
As mentioned in the main paper, Tables~\ref{tab:appendix-mate} and~\ref{tab:appendix-masc} report the complete results on the intermediate subtasks, namely MATE and MASC. ACER consistently achieves competitive or state-of-the-art performance on both benchmarks, indicating that the improvements in end-to-end JMABSA are supported by strong performance on the underlying subtasks.

\begin{table*}[t]
\centering
\begin{tabular}{lcccccccc}
\toprule
\multirow{2}{*}{\textbf{Model}}
&
\multirow{2}{*}{\textbf{Year}}
&
\multicolumn{3}{c}{\textbf{Twitter-2015}}
&
\multicolumn{3}{c}{\textbf{Twitter-2017}}
\\
\cmidrule(lr){3-5}
\cmidrule(lr){6-8}

&
&
\textbf{P}
&
\textbf{R}
&
\textbf{F1}
&
\textbf{P}
&
\textbf{R}
&
\textbf{F1}
\\

\midrule

UMT
& 2021
& 77.8 & 81.7 & 79.7
& 86.7 & 86.8 & 86.7 \\

JML
& 2022
& 83.6 & 81.2 & 82.4
& 92.0 & 90.7 & 91.4 \\

VLP
& 2022
& 83.6 & 87.9 & 85.7
& 90.8 & 92.6 & 91.7 \\

CMMT
& 2022
& 83.9 & 88.1 & 85.9 
& 92.2 & 93.9 & 93.1 \\

AoM
& 2023
& 84.6 & 87.9 & 86.2
& 91.8 & 92.8 & 92.3 \\

DEQA
& 2025
& 86.6 & 89.5 & 88.0
& 93.8 & 95.1 & 94.4 \\

AETS
& 2025
& 89.4 & 92.5 & 90.9
& 93.3 & 97.3 & 95.3 \\

\midrule

\textbf{ACER}
&
\textbf{Ours}
&
\textbf{91.1 $\pm$ 0.14}
&
\textbf{93.8 $\pm$ 0.09}
&
\textbf{92.4 $\pm$ 0.11}
&
\textbf{94.2 $\pm$ 0.11}
&
\textbf{97.8 $\pm$ 0.13}
&
\textbf{96.0 $\pm$ 0.10}
\\

\bottomrule
\end{tabular}

\caption{MATE results on Twitter-2015 and Twitter-2017.}
\label{tab:appendix-mate}
\end{table*}

\begin{table*}[t]
\centering
\setlength{\tabcolsep}{5pt}
\begin{tabular}{lcccccc}
\toprule

\multirow{2}{*}{\textbf{Model}}
&
\multirow{2}{*}{\textbf{Year}}
&
\multicolumn{2}{c}{\textbf{Twitter-2015}}
&
\multicolumn{2}{c}{\textbf{Twitter-2017}}
\\

\cmidrule(lr){3-4}
\cmidrule(lr){5-6}

&
&
\textbf{Acc.}
&
\textbf{F1}
&
\textbf{Acc.}
&
\textbf{F1}

\\

\midrule

UMT
& 2021
& -- & --
& -- & -- \\

JML
& 2022
& 78.7 & --
& 72.7 & -- \\

VLP
& 2022
& 78.6 & 73.8
& 73.8 & 71.8 \\

CMMT
& 2022
& 77.9 & - & 73.8 & - \\

AoM
& 2023
& 80.2 & 75.9
& 76.4 & 75.0 \\

DEQA
& 2025
& 82.1 & 77.6
& 75.8 & 75.1 \\

AETS
& 2025
& 79.5 & 80.8
& 76.6 & 75.2 \\

\midrule

\textbf{ACER}
&
\textbf{Ours}
&
\textbf{84.3 $\pm$ 0.22}
&
\textbf{82.1 $\pm$ 0.18}
&
\textbf{77.2 $\pm$ 0.11}
&
\textbf{76.8 $\pm$ 0.07}
\\

\bottomrule
\end{tabular}

\caption{MASC results on Twitter-2015 and Twitter-2017.}
\label{tab:appendix-masc}
\end{table*}

As shown in Table~\ref{tab:mate_ablation}, \textit{w/o Verification}
causes the largest precision and F1 degradation on MATE while retaining
relatively high recall. This confirms that candidate verification mainly
filters unsupported aspect proposals rather than generating additional
candidates. Structured supervision and visual evidence also improve
aspect extraction by supporting more reliable candidate assessment.

Table~\ref{tab:masc_ablation} shows that visual evidence is particularly
important for sentiment classification. \textit{w/o Vis. Evidence}
produces the largest degradation, while \textit{w/o Usefulness} also
consistently reduces performance, confirming that aligned visual content
should be selectively incorporated according to its sentiment
usefulness. \textit{w/o Verification} is not reported for MASC because
MASC is evaluated with gold aspects and therefore bypasses candidate
verification.

\subsubsection{C.2 Extended Ablation Studies}
\label{app:extended_ablation}

We further report ablation results on the intermediate MATE and MASC
subtasks. These results clarify how each component affects aspect
extraction and sentiment classification separately.

\begin{table*}[t]
\centering
\small
\setlength{\tabcolsep}{4.2pt}
\begin{tabular}{lcccccc}
\toprule
\multirow{2}{*}{\textbf{Model}}
& \multicolumn{3}{c}{\textbf{Twitter-2015}}
& \multicolumn{3}{c}{\textbf{Twitter-2017}} \\
\cmidrule(lr){2-4}
\cmidrule(lr){5-7}
& \textbf{P}
& \textbf{R}
& \textbf{F1}
& \textbf{P}
& \textbf{R}
& \textbf{F1} \\
\midrule
w/o Supervision
& 88.9 $\pm$ 0.25
& 92.7 $\pm$ 0.20
& 90.8 $\pm$ 0.18
& 92.1 $\pm$ 0.22
& 96.5 $\pm$ 0.16
& 94.2 $\pm$ 0.17 \\

w/o Usefulness
& 89.8 $\pm$ 0.21
& 93.1 $\pm$ 0.18
& 91.4 $\pm$ 0.16
& 93.5 $\pm$ 0.17
& 97.0 $\pm$ 0.13
& 95.2 $\pm$ 0.14 \\

w/o Verification
& 86.7 $\pm$ 0.30
& 94.1 $\pm$ 0.19
& 90.2 $\pm$ 0.23
& 89.4 $\pm$ 0.28
& 97.5 $\pm$ 0.15
& 93.3 $\pm$ 0.21 \\

w/o Vis. Evidence
& 89.2 $\pm$ 0.24
& 92.9 $\pm$ 0.21
& 91.0 $\pm$ 0.19
& 92.6 $\pm$ 0.20
& 96.8 $\pm$ 0.14
& 94.7 $\pm$ 0.16 \\
\midrule
\textbf{ACER}
& \textbf{91.1 $\pm$ 0.14}
& \textbf{93.8 $\pm$ 0.09}
& \textbf{92.4 $\pm$ 0.11}
& \textbf{94.2 $\pm$ 0.11}
& \textbf{97.8 $\pm$ 0.13}
& \textbf{96.0 $\pm$ 0.10} \\
\bottomrule
\end{tabular}
\caption{Extended ablation results on the MATE subtask.}
\label{tab:mate_ablation}
\end{table*}

\begin{table*}[t]
\centering
\small
\setlength{\tabcolsep}{5.0pt}
\begin{tabular}{lcccc}
\toprule
\multirow{2}{*}{\textbf{Model}}
& \multicolumn{2}{c}{\textbf{Twitter-2015}}
& \multicolumn{2}{c}{\textbf{Twitter-2017}} \\
\cmidrule(lr){2-3}
\cmidrule(lr){4-5}
& \textbf{Acc.}
& \textbf{Macro-F1}
& \textbf{Acc.}
& \textbf{Macro-F1} \\
\midrule
w/o Supervision
& 81.7 $\pm$ 0.31
& 79.4 $\pm$ 0.28
& 74.9 $\pm$ 0.24
& 74.1 $\pm$ 0.20 \\

w/o Usefulness
& 82.5 $\pm$ 0.25
& 80.3 $\pm$ 0.22
& 76.1 $\pm$ 0.19
& 75.4 $\pm$ 0.16 \\

w/o Vis. Evidence
& 81.2 $\pm$ 0.29
& 78.9 $\pm$ 0.25
& 74.6 $\pm$ 0.22
& 73.7 $\pm$ 0.18 \\
\midrule
\textbf{ACER}
& \textbf{84.3 $\pm$ 0.22}
& \textbf{82.1 $\pm$ 0.18}
& \textbf{77.2 $\pm$ 0.11}
& \textbf{76.8 $\pm$ 0.07} \\
\bottomrule
\end{tabular}
\caption{Extended ablation results on the MASC subtask.}
\label{tab:masc_ablation}
\end{table*}

\begin{table*}[t]
\centering
\small
\begin{tabular}{llll}
\toprule
\textbf{Provider} & \textbf{Displayed Name} &
\textbf{API Model ID} & \textbf{Access Date} \\
\midrule
Alibaba Cloud & Qwen3.7-Plus &
\texttt{qwen3.7-plus} & 2026-06-17 \\
Anthropic & Claude Opus 4.8 &
\texttt{claude-opus-4-8} & 2026-06-23 \\
OpenAI & GPT-5.5 &
\texttt{gpt-5.5-2026-04-23} & 2026-06-30 \\
\bottomrule
\end{tabular}
\caption{Model versions, API identifiers, providers, and access dates of the general-purpose MLLMs used in our experiments.}
\label{tab:mllm-api-details}
\end{table*}

As shown in Table~\ref{tab:mate_ablation}, \textit{w/o Verification}
causes the largest precision and F1 degradation on MATE while retaining
relatively high recall. This confirms that candidate verification mainly
filters unsupported aspect proposals rather than generating additional
candidates. Structured supervision and visual evidence also improve
aspect extraction by supporting more reliable candidate assessment.

Table~\ref{tab:masc_ablation} shows that visual evidence is particularly
important for sentiment classification. \textit{w/o Vis. Evidence}
produces the largest degradation, while \textit{w/o Usefulness} also
consistently reduces performance, confirming that aligned visual content
should be selectively incorporated according to its sentiment
usefulness. \textit{w/o Verification} is not reported for MASC because
MASC is evaluated with gold aspects and therefore bypasses candidate
verification.

\subsection{D. Large Multimodal Model Evaluation}

\subsubsection{D.1 Prompting Details for General-purpose MLLMs}

We evaluate GPT-5.5, Claude 4.8, and Qwen3.7-Plus under the same zero-shot prompting setting. The models receive only the original tweet and image as input, without access to the Twitter-2015/2017 training data or any task-specific demonstrations. Temperature is fixed to 0 for deterministic decoding, and each instance is evaluated once. All predictions are generated through the official APIs using the latest available model versions at the time of evaluation. The models are instructed to jointly identify aspect terms and predict their sentiment labels. To ensure fair comparison, all outputs are parsed into a unified JSON format. Aspect spans are matched to the gold annotations using exact span matching, following the evaluation protocol adopted for all other methods. Invalid or unparsable outputs are treated as incorrect predictions.

\begin{table}[h]
\centering
\small
\begin{tabular}{lc}
\toprule
Setting & Value \\
\midrule
Inference & Zero-shot \\
Temperature & 0.0 \\
Top-$p$ & 1.0 \\
Decoding & Greedy \\
Number of Runs & 1 \\
Input & Tweet + Image \\
Training Examples & None \\
Task-specific Fine-tuning & No \\
Output Format & JSON \\
\bottomrule
\end{tabular}
\caption{Inference configuration for general-purpose MLLMs.}
\label{tab:configuration for MLLMs}
\end{table}

\begin{tcolorbox}[
title={Zero-shot Prompt for General-purpose MLLMs},
colback=gray!5,
colframe=gray!60,
boxrule=0.5pt,
arc=2mm,
left=2mm,
right=2mm,
top=1mm,
bottom=1mm,
fonttitle=\bfseries,
breakable]

\small

\textbf{System Prompt}

You are given a social media post consisting of a tweet and its associated image.

Your task is to perform end-to-end Multimodal Aspect-Based Sentiment Analysis.

\textbf{Instructions}

\begin{enumerate}
    \item Identify every aspect term explicitly mentioned in the tweet.
    \item For each identified aspect, predict exactly one sentiment label from: \textbf{POSITIVE, NEUTRAL, NEGATIVE}
    \item Only extract aspect terms that explicitly appear in the tweet. Do not infer new aspects from the image.
    \item Return the results in valid JSON format only. Do not provide explanations or additional text.
\end{enumerate}

\textbf{Output Format}

\begin{verbatim}
{
  "aspects": [
    {
      "term": "<aspect term>",
      "sentiment": "<POS|NEU|NEG>"
    }
  ]
}
\end{verbatim}

\textbf{Input}

Tweet:
\texttt{<Tweet>}

Image:
\texttt{<Image>}

\end{tcolorbox}

\subsubsection{D.2 Model Versions and API Details}
Table~\ref{tab:mllm-api-details} summarizes the MLLMs used in our experiments, including their providers, displayed names, exact API model identifiers, and access dates.

\subsection{E. Sensitivity and Stability Analysis}

\begin{figure*}[t]
\centering
\includegraphics[width=0.8\textwidth]{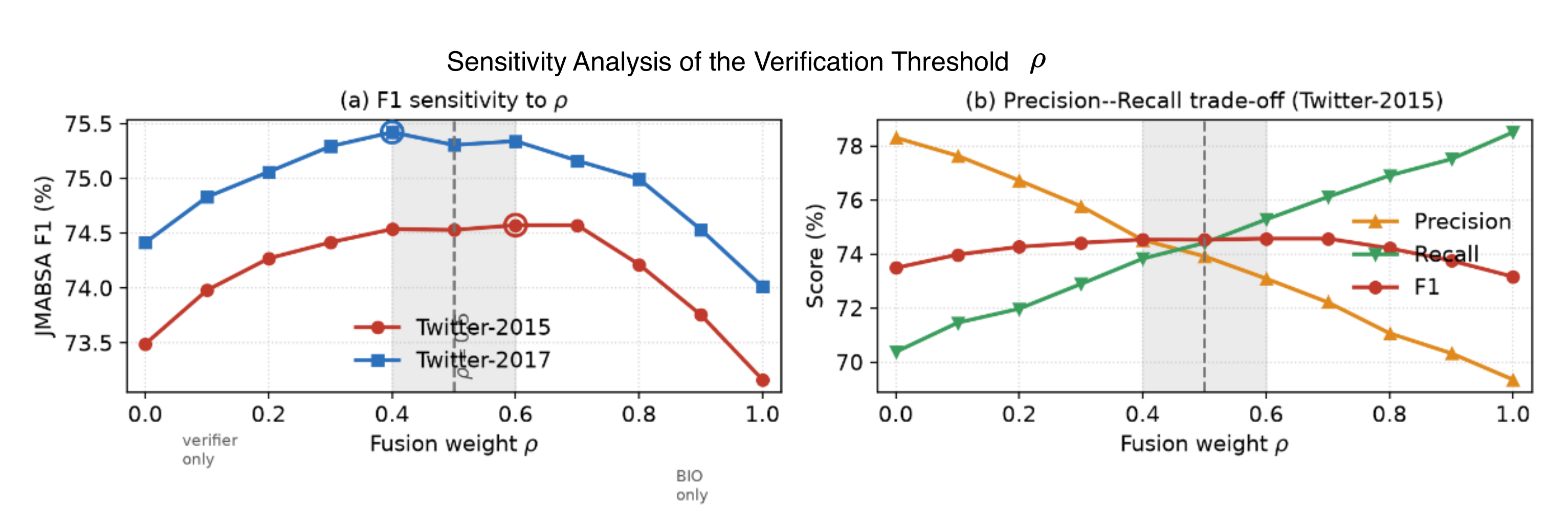}
\caption{Sensitivity of ACER to the fusion weight $\rho$. (a)~JMABSA F1 on
Twitter-2015 and Twitter-2017 as $\rho$ varies; the shaded band marks the
robust region $\rho\in[0.4,0.6]$ and the dashed line marks the default
$\rho=0.5$. The two ends correspond to the degenerate ``verifier-only''
($\rho=0$) and ``BIO-only'' ($\rho=1$) settings. (b)~Precision, recall,
and F1 on Twitter-2015, illustrating the trade-off induced by $\rho$.}
\label{fig:rho_sensitivity}
\end{figure*}

\begin{figure*}[t]
\centering
\includegraphics[width=0.8\textwidth]{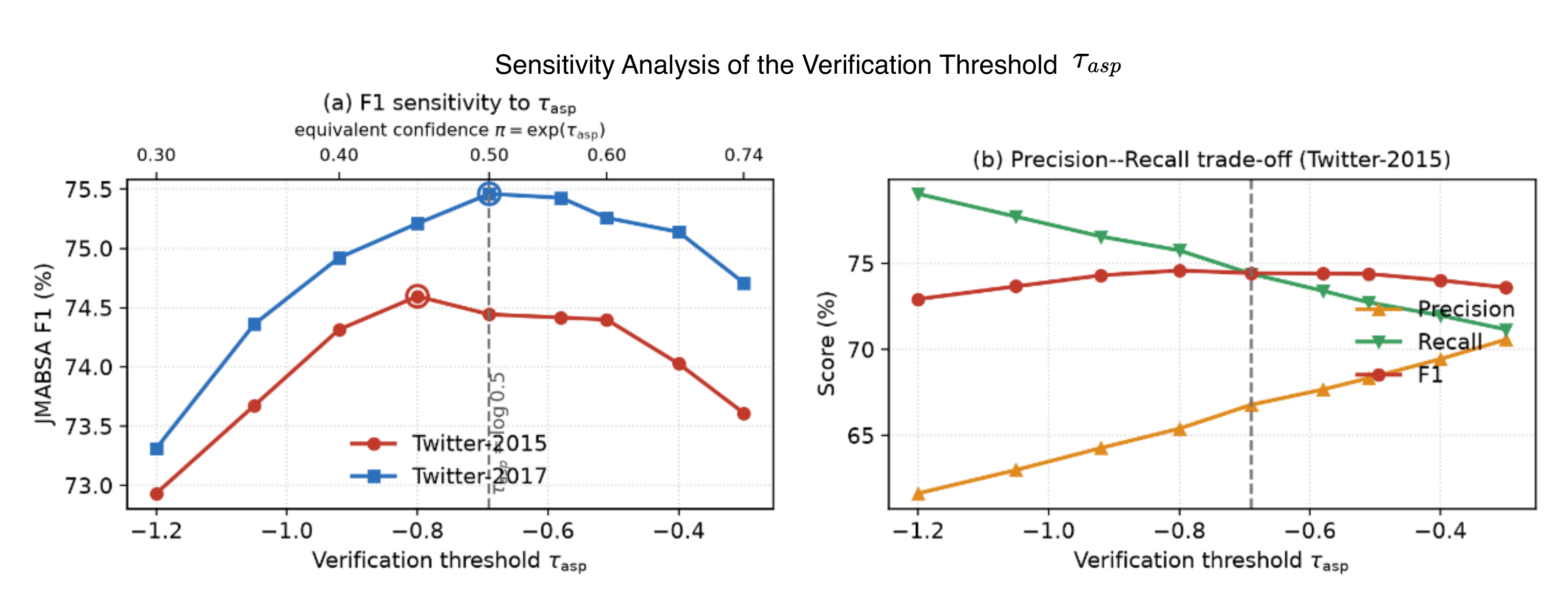}
\caption{Sensitivity of ACER to the verification threshold
$\tau_{\mathrm{asp}}$. (a)~JMABSA F1 on Twitter-2015 and Twitter-2017 as
$\tau_{\mathrm{asp}}$ varies; the top axis reports the equivalent
geometric-mean confidence $\pi=\exp(\tau_{\mathrm{asp}})$, and the dashed
line marks the default $\tau_{\mathrm{asp}}=\log 0.5$. (b)~Precision,
recall, and F1 on Twitter-2015, illustrating the precision--recall
trade-off induced by the threshold.}
\label{fig:tau_sensitivity}
\end{figure*}

\subsubsection{E.1 Fusion Weight Sensitivity}
\label{app:rho_sensitivity}

Figure~\ref{fig:rho_sensitivity}(a) shows that ACER is robust to the fusion weight $\rho$. JMABSA F1 remains stable over $\rho\in[0.4,0.6]$ on both datasets and reaches its best performance near the default value $\rho=0.5$. Performance decreases toward either extreme, particularly at $\rho=1$, where evidence verification is ignored. This demonstrates that proposal confidence and verification confidence provide complementary information.

Figure~\ref{fig:rho_sensitivity}(b) further reveals a clear precision--recall trade-off. Increasing $\rho$ places greater emphasis on BIO proposals, retaining more candidates and thereby improving recall at the cost of precision. The default $\rho=0.5$ achieves the best balance and is therefore used in all experiments.

\subsubsection{E.2 Threshold Sensitivity}
\label{app:tau_sensitivity}

Figure~\ref{fig:tau_sensitivity}(a) shows that ACER is also insensitive to the verification threshold $\tau_{\mathrm{asp}}$. JMABSA F1 remains stable across a broad range around the default setting and peaks close to $\tau_{\mathrm{asp}}=\log 0.5$ on both datasets, suggesting that the selected threshold generalizes without dataset-specific tuning.

As shown in Figure~\ref{fig:tau_sensitivity}(b), increasing the threshold makes candidate verification more conservative, improving precision while reducing recall. A lower threshold retains more candidates and produces the opposite trend. The default threshold lies near the optimal precision--recall balance and yields the highest overall F1. These results confirm that ACER is robust to moderate variations in both $\rho$ and $\tau_{\mathrm{asp}}$.

\subsection{F. Failure Cases Analysis}
\label{app:failure_cases}

\begin{figure}[!t]
\centering
\includegraphics[width=\columnwidth]{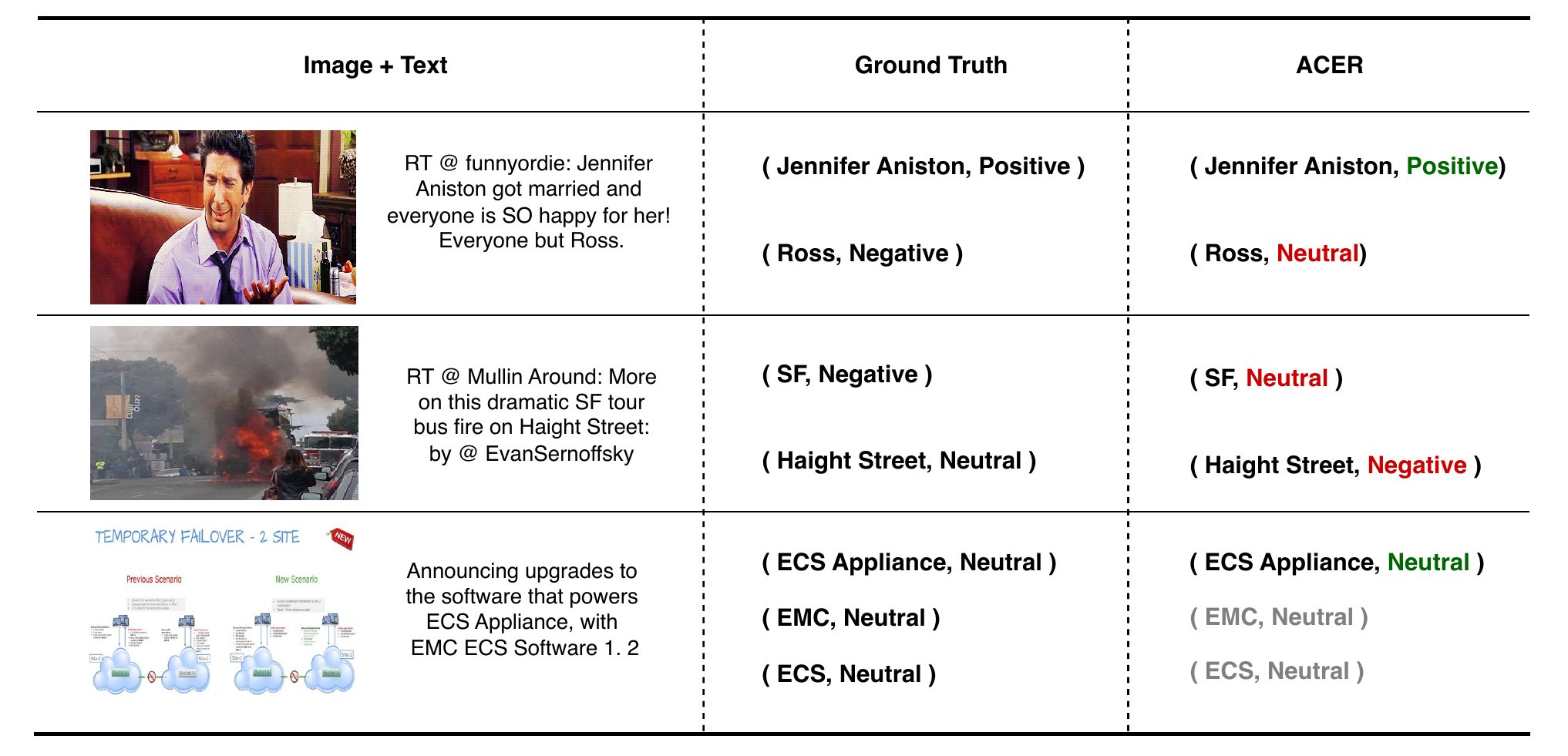}
\caption{Representative failure cases of ACER on end-to-end JMABSA.}
\label{fig:failure_case}
\end{figure}

As shown in Figure~\ref{fig:failure_case}, the failure cases reveal three remaining limitations of ACER. First, the model may detect the correct sentiment but assign it to the wrong aspect, as in the bus-fire example involving \textit{SF} and \textit{Haight Street}. Second, it may miss contrastive sentiment exceptions, such as the negative sentiment toward \textit{Ross} despite explicit textual and visual cues. Third, ACER can under-extract aspects when multiple nested or closely related entities occur, retaining only the most salient candidate. These cases suggest that finer aspect--evidence association and improved multi-aspect recall remain important directions for future work.

\subsection{G. Efficiency and Resource Analysis}
\label{app:efficiency}

We report the model size, training cost, and inference efficiency of
ACER. All runtime measurements are conducted on a single NVIDIA RTX
4090 GPU with a batch size of one. Latency is averaged over the complete
test set after 100 warm-up iterations and excludes data loading and
offline evidence annotation. No MLLM is used during inference.

\paragraph{Model Size.}

ACER uses RoBERTa-base as the text encoder and the visual tower of a
frozen CLIP ViT-B/32 as the image encoder. The complete model contains
219.2M parameters, of which 131.3M are trainable. The alignment,
usefulness, evidence aggregation, and candidate verification modules
together introduce 6.2M parameters beyond the text--image backbone.
Because the CLIP encoder is frozen, its parameters contribute to model
storage but not to gradient optimization.

\begin{table}[t]
\centering
\small
\setlength{\tabcolsep}{4.5pt}
\begin{tabular}{lcc}
\toprule
\textbf{Model}
& \textbf{Total Params.}
& \textbf{Trainable Params.} \\
\midrule
Text--image backbone
& 213.0M
& 125.1M \\

ACER w/o Verification
& 218.4M
& 130.5M \\

\textbf{ACER}
& \textbf{219.2M}
& \textbf{131.3M} \\
\bottomrule
\end{tabular}
\caption{Parameter statistics of ACER.}
\label{tab:model-size}
\end{table}

\paragraph{Training Cost.}

ACER is trained for 20 epochs using a single RTX 4090 GPU. One training
run requires approximately 1.7 GPU-hours on Twitter-2015 and 1.9
GPU-hours on Twitter-2017. The three-seed experiments therefore consume
5.1 and 5.7 GPU-hours, respectively. Peak training memory remains below
14GB on both datasets.

\begin{table}[t]
\centering
\small
\setlength{\tabcolsep}{4.2pt}
\begin{tabular}{lcccc}
\toprule
\textbf{Dataset}
& \textbf{Epochs}
& \textbf{Time/Run}
& \textbf{3-Seed Cost}
& \textbf{Peak Memory} \\
\midrule
Twitter-2015
& 20
& 1.7 h
& 5.1 GPU-h
& 13.6 GB \\

Twitter-2017
& 20
& 1.9 h
& 5.7 GPU-h
& 13.8 GB \\
\bottomrule
\end{tabular}
\caption{Training cost of ACER on a single RTX 4090 GPU.}
\label{tab:training-cost}
\end{table}

Structured evidence annotations are generated once before training and
reused across all random seeds and ablation experiments. This offline
teacher stage is separate from student-model optimization and introduces
no inference-time cost.

\paragraph{Inference Efficiency.}

Table~\ref{tab:inference-efficiency} compares the complete model with
controlled internal variants under the same hardware and evaluation
settings. ACER processes one instance in 21.1ms and achieves a throughput
of 47.4 instances per second. Compared with the text--image backbone,
the complete evidence reasoning pipeline adds 2.4ms of latency and
0.21GB of peak GPU memory.

Candidate verification itself introduces only 0.8ms per instance,
reducing throughput from 49.3 to 47.4 instances per second. Thus, the
alignment, usefulness, and verification modules provide explicit
evidence reasoning with modest computational overhead.

\begin{table}[t]
\centering
\small
\setlength{\tabcolsep}{3.8pt}
\begin{tabular}{lccc}
\toprule
\textbf{Model}
& \textbf{Latency}
& \textbf{Throughput}
& \textbf{Peak Memory} \\
& \textbf{(ms/inst.)}
& \textbf{(inst./s)}
& \textbf{(GB)} \\
\midrule
Text--image backbone
& 18.7
& 53.5
& 2.41 \\

ACER w/o Verification
& 20.3
& 49.3
& 2.55 \\

\textbf{ACER}
& \textbf{21.1}
& \textbf{47.4}
& \textbf{2.62} \\
\bottomrule
\end{tabular}
\caption{Inference efficiency on a single RTX 4090 GPU.}
\label{tab:inference-efficiency}
\end{table}

Overall, ACER adds approximately 12.8
text--image backbone, while candidate verification alone accounts for
only 3.9
verification. These results indicate that ACER's performance gains do
not rely on expensive iterative generation or inference-time MLLM
reasoning.

\end{document}